\documentclass{article}

\usepackage[T1]{fontenc}
\usepackage{microtype}
\usepackage{graphicx}
\usepackage{subcaption}
\usepackage{booktabs}
\usepackage{array}
\usepackage{multirow}
\usepackage{hyperref}

\usepackage[preprint]{icml2027}

\makeatletter
\renewcommand{\printAffiliationsAndNotice}[1]{\global\icml@noticeprintedtrue%
  \stepcounter{@affiliationcounter}%
  {\let\thefootnote\relax\footnotetext{\hspace*{-\footnotesep}\ificmlshowauthors #1\fi%
    \ifdefined\icmlcorrespondingauthor@text%
      Correspondence to: \icmlcorrespondingauthor@text.%
    \fi%

    \ \\
    \Notice@String
  }}%
}
\makeatother

\usepackage{amsmath}
\usepackage{amssymb}
\usepackage{mathtools}
\usepackage{amsthm}
\usepackage[capitalize,noabbrev]{cleveref}

\theoremstyle{plain}

\theoremstyle{definition}

\theoremstyle{remark}

\crefname{assumption}{Assumption}{Assumptions}
\crefname{appendix}{Appendix}{Appendices}

\graphicspath{{figures/}}

\icmltitlerunning{Starved by Attention: Mitigating Silent Expert Death in Sparse MoEs}

\begin{document}

\twocolumn[
  \icmltitle{Starved by Attention: Mitigating Silent Expert Death in Sparse MoEs\texorpdfstring{\\}{ }
    via Transient Language-Modeling Auxiliary Loss}

  \icmlsetsymbol{equal}{*}

  \begin{icmlauthorlist}
    \icmlauthor{Hongye Jin}{}
    \icmlauthor{Linwei Li}{}
    \icmlauthor{Xiaotian Han}{}
    \icmlauthor{Xin Liu}{}
    \icmlauthor{Haoyang Wen}{}
    \icmlauthor{Sha Li}{}
    \icmlauthor{Chia-Yuan Chang}{}
    \icmlauthor{Qingyu Yin}{}
    \icmlauthor{Tuo Zhao}{}
    \icmlauthor{Binxuan Huang}{}
  \end{icmlauthorlist}

  \icmlcorrespondingauthor{Hongye Jin}{mooler0410@gmail.com}

  \icmlkeywords{Mixture-of-Experts, Pretraining Dynamics, Auxiliary Supervision, Attention Localization}

  \vskip 0.3in
]

\printAffiliationsAndNotice{}

\begin{abstract}
Sparse mixture-of-experts (MoE) language models can lose functional use of entire lower-layer routed-expert banks during pretraining behind smooth loss curves and balanced steady-state routing---a failure mode we call \emph{silent expert death}. Observing that these collapsed early layers receive severely weakened learning signals after a brief initial window, we introduce \textbf{Language Modeling Loss as an Auxiliary Loss (LLAL)}, which attaches a temporary next-token prediction loss---reusing the primary output head---to the first MoE layer at the start of training and removes it entirely thereafter. Adding less than $0.4\%$ extra training FLOPs at scale and zero permanent parameters or inference cost, LLAL yields a $\mathbf{1.20\times}$ improvement in computation efficiency according to our fitted scaling law, consistently improves downstream accuracy up to 180B parameters, and also significantly improves router load balance without targeting routing directly. We trace both silent expert death and LLAL's effectiveness to \emph{attention starvation} coupled with Pre-Norm gradient dilution---a mechanism confirmed by sublayer gradient dissections and temporary narrow sliding-window attention (SWA) probes.
\end{abstract}

\begin{figure}[t]
  \centering
  \includegraphics[width=\columnwidth]{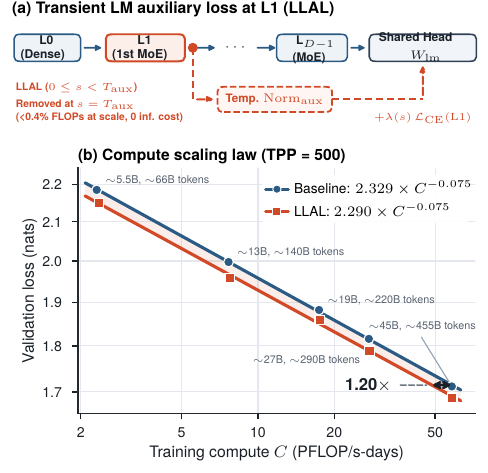}
  \caption{\textbf{Transient Language Modeling Loss as an Auxiliary Loss (LLAL) yields $1.20\times$ computation efficiency at zero inference cost.} \textbf{(a)} How LLAL works on our sparse MoE testbed ($\mathrm{L0}$: dense; $\mathrm{L1}$--$\mathrm{L}_{D-1}$: sparse MoE): LLAL attaches a temporary $\mathrm{Norm}_{\text{aux}}$ and reuses the shared output head $W_{\text{lm}}$ at $\mathrm{L1}$ during steps $0 \le s < T_{\text{aux}}$, then removes the branch entirely. \textbf{(b)} Held-out validation loss (nats, $\downarrow$) vs.\ training compute $C$ (PFLOP/s-days, including LLAL FLOPs) across five top-$8/768$ MoE scales ($5.5\text{B}$--$45.3\text{B}$) at a fixed $\mathrm{TPP} = 500$ token budget ($T_{\text{aux}} = 2{,}000$): LLAL yields $\mathbf{1.20\times}$ computation efficiency.}
  \label{fig:hero}
  \vskip -0.12in
\end{figure}

\section{Introduction}
\label{sec:intro}

\begin{figure*}[t]
  \centering
  \includegraphics[width=\textwidth]{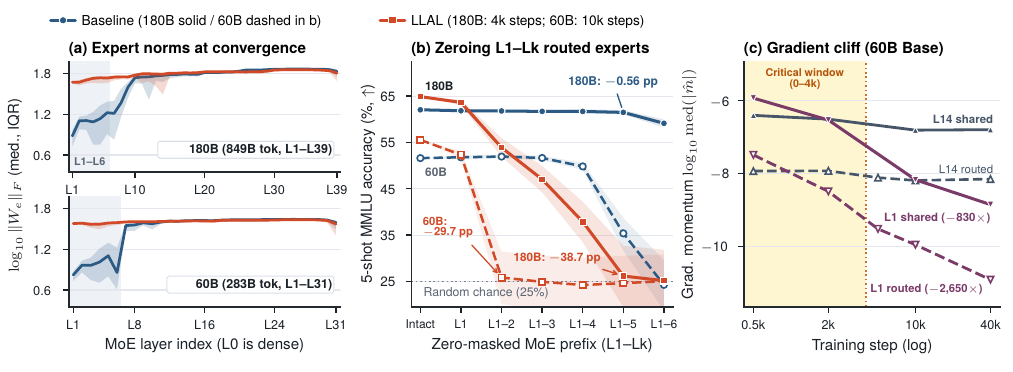}
  \caption{\textbf{Silent expert death in early MoE layers and its rescue by LLAL across 60B and 180B models} ($\mathrm{L0}$ dense; top-$8/768$ MoE with one shared expert across $\mathrm{L1}$--$\mathrm{L31}$ at 60B [$283\text{B}$ tokens, $90\text{k}$ steps, $T_{\text{aux}} = 10\text{k}$] and $\mathrm{L1}$--$\mathrm{L39}$ at 180B [$849\text{B}$ tokens, $135\text{k}$ steps, $T_{\text{aux}} = 4\text{k}$]). \textbf{(a)} Routed-expert weight norms ($\log_{10}\|W_e\|_F$, median and IQR across $768$ experts per layer): \texttt{Baseline} shrinks by $\approx 10\times$ in $\mathrm{L1}$--$\mathrm{L6}$, whereas LLAL keeps all layers healthy. \textbf{(b)} In-framework 5-shot MMLU accuracy ($\%$, $\uparrow$; 95\% subject-cluster bootstrap bands) under cumulative zero-masking of $\mathrm{L1}$--$\mathrm{L}k$ routed experts: masking $\mathrm{L1}$--$\mathrm{L5}$ shifts 180B \texttt{Baseline} by just $-0.56$~pp ($\mathrm{L1}$--$\mathrm{L3}$ shifts 60B \texttt{Baseline} by $+0.04$~pp), whereas 180B LLAL drops $-38.73$~pp ($64.89\% \to 26.16\%$) and 60B LLAL drops $-29.71$~pp on $\mathrm{L1}$--$\mathrm{L2}$ ($55.55\% \to 25.84\%$) to random chance ($25\%$). \textbf{(c)} AdamW first-moment gradient magnitude $\log_{10}\operatorname{med}(|\hat{m}|)$ in 60B \texttt{Baseline} across steps $500$--$40\text{k}$: after the initial $0$--$4\text{k}$ window, both $\mathrm{L1}$ routed experts ($-2{,}650\times$) and the $\mathrm{L1}$ shared expert ($-830\times$) collapse together while mid-depth $\mathrm{L14}$ stays flat.}
  \label{fig:collapse}
  \vskip -0.08in
\end{figure*}

Sparse mixture-of-experts (MoE) transformers scale model capacity at modest per-token cost by activating only a small top-$K$ subset of $E$ routed feed-forward experts per layer \cite{shazeer2017outrageously,lepikhin2021gshard,dai2024deepseekmoe,krajewski2024scaling,deepseekai2024v3}. During pretraining, practitioners rely on smooth loss curves, router load-balance metrics \cite{fedus2022switch,wang2024auxfree}, and gradient norms to verify that training is healthy. We uncover a systematic pretraining pathology that evades these standard monitors: \emph{silent expert death} in lower MoE layers. Across pretraining runs from 5B to 180B parameters---as well as multiple publicly released MoE checkpoints with $256$ to $512$ experts per layer (\cref{app:opensource})---early routed experts contribute almost nothing at convergence, and under standard AdamW their weight norms often collapse as well (\cref{fig:collapse}a). In our 180B run, zero-masking all $3{,}840$ routed experts across the first five MoE layers ($22.6\text{B}$ parameters, $13\%$ of total capacity) shifts 5-shot MMLU accuracy by just $-0.56$ percentage points (\cref{fig:collapse}b).

Although shrunken shallow weight norms initially flagged this anomaly in our early explorations (\cref{fig:collapse}a), silent expert death is not merely an optimizer-floor or load-balancing artifact: optimizer and routing settings that preserve normal shallow weight norms or enforce tight early dispatch still leave lower-layer routed experts functionally inactive (\cref{sec:phenomenon}). Instead, inspecting gradient momentum in saved optimizer states reveals a sharp early cliff: learning signals reaching the first MoE layer ($\mathrm{L1}$)---across both routed experts and the always-active shared expert---plunge by roughly three orders of magnitude right after the first few thousand steps while mid-depth signals remain steady (\cref{fig:collapse}c), leaving lower MoE layers bypassed as deeper blocks take over prediction.

Motivated by supplying direct, task-aligned signal to these signal-starved early layers before this window closes, we introduce \textbf{Language Modeling Loss as an Auxiliary Loss (LLAL)} (\cref{fig:hero}a, \cref{sec:method}): a temporary next-token cross-entropy loss attached to $\mathrm{L1}$ through the \emph{shared} language-modeling head and linearly annealed to zero within $2{,}000$--$10{,}000$ steps. Removing both the auxiliary loss and its normalization afterward leaves the inference architecture completely unchanged. Requiring $< 0.4\%$ extra training FLOPs at scale and zero permanent parameters or inference cost, LLAL delivers $\mathbf{1.20\times}$ computation efficiency across a five-scale scaling law at $\mathrm{TPP} = 500$ tokens per active non-embedding parameter (\cref{fig:hero}b), restores strong causal reliance on early experts (\cref{fig:collapse}a,b), significantly improves router load balance without targeting routing directly, and improves downstream accuracy across scales and horizons up to 180B parameters and $1.88\text{T}$ tokens (\cref{tab:downstream}), while reclaiming $6$--$9$ layers of effective depth across the network (\cref{fig:cka_depth}).

We trace both silent expert death and LLAL's effectiveness to \emph{attention starvation} coupled with Pre-Norm gradient dilution (\cref{sec:mechanism}). Sublayer dissections of LLAL reveal a striking asymmetry: supervising $\mathrm{L1}$'s MoE experts while bypassing $\mathrm{L1}$'s attention fails completely, whereas supervising $\mathrm{L1}$'s \emph{attention} alone---sending zero auxiliary gradient to any MoE expert---rescues all MoE layers (\cref{fig:starvation}). On $8{,}192$-token training sequences, near-uniform initial causal softmax spreads attention across thousands of preceding tokens, depriving shallow experts of local multi-token context so they can only fit replaceable token-wise mappings; once mid-depth blocks contextualize and expand residual norm $\|\mathbf{h}\|_2$, Pre-Norm scaling ($\propto 1/\|\mathbf{h}\|_2$) and $K/E$ routing sparsity attenuate shallow updates into collapse. In short, early experts die while waiting for lower-layer attention modules to form meaningful local signals. Temporarily restricting $\mathrm{L1}$ to narrow sliding-window attention (\texttt{Early-SWA-16}; \cref{fig:swa}) also rescues early expert layers, directly confirming this mechanism.

Our main contributions are:
\begin{itemize}
  \item \textbf{Silent expert death (\cref{sec:phenomenon}):} We show that lower-layer routed experts become functionally inactive during sparse MoE LLM pretraining despite smooth loss curves and balanced routing, driven by a $10^3\times$ collapse of shallow learning signals after a brief initial window.
  \item \textbf{LLAL and $1.20\times$ computation efficiency (\cref{sec:method}, \cref{sec:effective_depth}):} Transient language-modeling supervision at $\mathrm{L1}$ (<$0.4\%$ extra FLOPs at scale, zero inference cost) achieves $1.20\times$ computation efficiency at $\mathrm{TPP} = 500$, much better router load balance than the baseline, consistent downstream gains up to 180B parameters and $1.88\text{T}$ tokens, and $6$--$9$ layers of reclaimed effective depth under CKA and LogitLens.
  \item \textbf{Attention starvation mechanism (\cref{sec:mechanism}):} Sublayer dissections of LLAL and temporary narrow SWA probes show that early routed experts die while waiting for lower-layer attention modules to form meaningful local signals---a bottleneck LLAL breaks by rapidly localizing a subset of early attention heads.
\end{itemize}

\section{Silent Expert Death in Early MoE Layers}
\label{sec:phenomenon}

\subsection{Architecture and Pretraining Setup}
\label{sec:setup}

\textbf{Backbone and token-to-parameter ratios (TPP).} Transformer blocks are zero-indexed ($\mathrm{L0}, \dots, \mathrm{L}_{D-1}$). Controlled runs use a Pre-Norm multi-head latent attention (MLA) backbone \cite{deepseekai2024v2,deepseekai2024v3} in Megatron-Core with rotary embeddings, $\mathrm{RMSNorm}$, one initial dense SwiGLU block ($\mathrm{L0}$), and $D - 1$ sparse MoE blocks ($\mathrm{L1}$--$\mathrm{L}_{D-1}$), each containing $E$ SwiGLU routed experts ($K = 8$ active per token) plus one always-active shared expert \cite{dai2024deepseekmoe}. Primary runs use fine-grained routing ($E = 768$); complementary 5B runs ($E = 512$, \cref{app:controls}), open-source MoE checkpoint audits ($E \in [256, 512]$, \cref{app:opensource}), and concurrent external pretraining reports \cite{alephalpha2026bienenelfe,dial2026marin} confirm that early expert collapse occurs broadly across sparse MoEs. Throughout, we define the token-to-parameter ratio ($\mathrm{TPP}$) as training tokens divided by active non-embedding parameters. Our 60B family ($D=32$, $d=1536$, $16$ heads, $56.69\text{B}$ stored and $1.11\text{B}$ active non-embedding parameters) trains for $90{,}000$ steps on packed $8{,}192$-token sequences ($283.1\text{B}$ tokens, $\mathrm{TPP} \approx 255$) under AdamW ($\epsilon = 10^{-8}$, weight decay $0.1$, cosine decay), alongside a $299{,}000$-step overtrained 60B pair ($1.88\text{T}$ tokens, $\mathrm{TPP} \approx 1{,}695$). Our 180B family ($D=40$, $d=2560$, $177.95\text{B}$ stored and $3.13\text{B}$ active non-embedding parameters) trains for $135{,}000$ steps ($849.3\text{B}$ tokens, $\mathrm{TPP} \approx 272$) under warmup--stable--decay (WSD; \cref{app:setup}).

\textbf{Routing and load balance.} Given normalized hidden state $\mathbf{x} \in \mathbb{R}^d$, router weights $W_r \in \mathbb{R}^{E \times d}$ produce sigmoid affinities $s_i(\mathbf{x}) = \sigma(\mathbf{w}_{r,i}^\top \mathbf{x})$. Following auxiliary-loss-free balancing \cite{wang2024auxfree}, top-$K$ selection uses $S(\mathbf{x}) = \operatorname{TopK}_i(s_i(\mathbf{x}) + b_i)$---where an online bias $b_i$ is nudged without gradients by $\pm \gamma$ ($\gamma = 10^{-3}$) to steer tokens toward underloaded experts without distorting gating weights---and combines expert outputs using unbiased affinities scaled by $\beta = 2.5$:
\begin{equation}
  \mathbf{y}_{\text{MoE}}(\mathbf{x}) = \mathbf{y}_{\text{shared}}(\mathbf{x}) + \beta \sum_{i \in S(\mathbf{x})} \frac{s_i(\mathbf{x})}{\sum_{j \in S(\mathbf{x})} s_j(\mathbf{x})} \, \mathbf{y}_i(\mathbf{x}).
  \label{eq:moe}
\end{equation}
Load imbalance is monitored via $\operatorname{MaxVio} = \max_i (L_i - \bar{L})/\bar{L}$ and $\operatorname{MinVio} = (\bar{L} - \min_i L_i)/\bar{L}$ relative to mean load $\bar{L}$ (peak overload and worst underload; $0$ = uniform).

\subsection{How the Collapse Manifests}
\label{sec:manifestation}

\textbf{Standard monitors look healthy while early expert norms shrink.} Throughout baseline 60B and 180B pretraining, training and validation losses decrease smoothly, global gradient norms remain well-behaved, and router dispatch converges to balanced steady-state load after early $\operatorname{MaxVio}$ transients. Inspecting per-layer weights, however, provided our initial diagnostic clue: under standard AdamW, routed-expert Frobenius norms $\|W_e\|_F$ in $\mathrm{L1}$--$\mathrm{L6}$ contract to roughly one-tenth of middle and upper layers at both 60B and 180B (\cref{fig:collapse}a), whereas shared experts retain normal norms.

\textbf{Causal prefix lesions.} Because weight norms alone do not measure functional utility, we zero-mask the routed sum in \cref{eq:moe} across cumulative prefixes $\mathrm{L1}$--$\mathrm{L}k$ during the forward pass (keeping shared experts, attention, and residuals intact), evaluating 5-shot exact-logit MMLU and MMLU-Pro inside our pretraining framework (intact models are evaluated via standardized \texttt{lm-eval} in \cref{tab:downstream}, agreeing within $\le 0.2$~pp; \cref{app:setup}). At 60B, disabling all $2{,}304$ routed experts in $\mathrm{L1}$--$\mathrm{L3}$ shifts MMLU by $+0.04$~pp before $\mathrm{L4}$--$\mathrm{L5}$ begin contributing ($-16.24$~pp across $\mathrm{L1}$--$\mathrm{L5}$; \cref{fig:collapse}b). At 180B, silent expert death spans five full MoE layers: zeroing all $3{,}840$ routed experts across $\mathrm{L1}$--$\mathrm{L5}$ ($22.6\text{B}$ parameters) changes MMLU by just $-0.56$~pp and MMLU-Pro by $-0.70$~pp.

\textbf{Early signal collapse beyond optimizer floors and routing settings.} Saved optimizer states reveal why early experts degenerate (\cref{fig:collapse}c): between steps $500$ and $40{,}000$, AdamW's first-moment gradient magnitude $|\hat{m}|$ plunges in $\mathrm{L1}$ by $2{,}650\times$ across routed experts and by $830\times$ in the router-free shared expert, whereas mid-depth $\mathrm{L14}$ stays flat. Under standard AdamW ($\epsilon = 10^{-8}$), sparse dispatch ($K/E \approx 1\%$) pushes shallow second-moment gradient RMS ($\sqrt{\hat{v}}$) below $\epsilon$; once $\sqrt{\hat{v}} + \epsilon \approx \epsilon$, adaptive normalization stalls while decoupled weight decay shrinks $\|W_e\|_F$ \cite{loshchilov2019decoupled}. Norm shrinkage, however, is only a visible symptom under $\epsilon = 10^{-8}$ rather than the root cause: lowering $\epsilon$ to $10^{-12}$, training with alternative optimizers such as Muon \cite{jordan2024muon,liu2025muon}, or tuning router and load-balancing settings preserves normal shallow weight norms, yet prefix lesions confirm that early routed experts remain functionally unused---whereas LLAL restores strong early-layer reliance across all of them (\cref{app:derivations,app:controls}).

\section{LLAL: Transient Language Modeling Loss as an Auxiliary Loss}
\label{sec:method}

\subsection{Motivation, Formulation, and Early Window}
\label{sec:recipe}

\textbf{Supplying direct task supervision to signal-starved early layers.} Because backpropagated task gradients reaching $\mathrm{L1}$--$\mathrm{L6}$ decay by orders of magnitude within the first few thousand steps (\cref{fig:collapse}c), early MoE layers quickly lose effective training signal while deeper blocks take over prediction. Unlike load-balancing regularizers---which redistribute tokens across experts without strengthening task gradients---the next-token language-modeling objective supplies a dense, high-rank, task-aligned learning signal. Because substantial lexical and local phrase structure is predictable at shallow depth \cite{schuster2022calm,elhoushi2024layerskip}, projecting an early layer's hidden state directly through the \emph{shared} language-modeling head creates an immediate prediction demand that upper layers ($> \ell$) cannot fulfill on the shallow layer's behalf.

Let $\mathbf{h}^{(\ell)} \in \mathbb{R}^d$ denote block $\mathrm{L}\ell$'s output and $W_{\text{lm}} \in \mathbb{R}^{V \times d}$ the primary output head. Over an active initial window $0 \le s < T_{\text{aux}}$, LLAL attaches a lightweight temporary normalization $\mathrm{Norm}_{\text{aux}}$ at the first MoE block ($\ell = 1$; pilot taps at $\ell \in \{3, 5\}$ rescue $\mathrm{L}\ell+$ while leaving $\mathrm{L1}$ behind) and reuses $W_{\text{lm}}$ (\cref{fig:hero}a):
\begin{equation}
  \begin{aligned}
    \mathcal{L}(s) &= \mathcal{L}_{\text{CE}}\!\left(W_{\text{lm}}\,\mathrm{Norm}_{\text{final}}(\mathbf{h}^{(D-1)}), y\right) \\
    &\quad + \lambda(s)\,\mathcal{L}_{\text{CE}}\!\left(W_{\text{lm}}\,\mathrm{Norm}_{\text{aux}}(\mathbf{h}^{(1)}), y\right),
  \end{aligned}
  \label{eq:llal}
\end{equation}
where $\lambda(s) = \lambda_0 \max(1 - s / T_{\text{aux}}, 0)$ with $\lambda_0 = 0.1$ (optionally stopping auxiliary gradients into $W_{\text{lm}}$ so the auxiliary branch updates only the shallow trunk and $\mathrm{Norm}_{\text{aux}}$; \cref{app:setup}). Once $s \ge T_{\text{aux}}$, both $\mathrm{Norm}_{\text{aux}}$ and the auxiliary loss are removed, leaving zero permanent parameters, zero pipeline-parallel cross-stage hooks for the remaining $95\%$--$99\%$ of pretraining, and zero inference overhead.

\textbf{Why apply LLAL only during a brief early window?} Restricting LLAL to the first few thousand steps rests on two empirical findings:
\begin{enumerate}
  \item \textbf{Early critical period for self-sustaining pathway formation:} Mirroring the shallow gradient cliff in \cref{fig:collapse}c, cross-layer pathway formation in sparse MoEs exhibits a sharp \emph{early critical period} \cite{achille2019critical,frankle2020early} over roughly the first $2{,}000$--$4{,}000$ steps ($1\%$--$5\%$ of pretraining). Supervising $\mathrm{L1}$ briefly during this window suffices for shallow blocks to establish useful contextual features that deeper layers build upon; once upper layers depend on $\mathrm{L1}$'s outputs, standard backpropagation from the primary loss sustains and strengthens $\mathrm{L1}$'s contribution after LLAL is removed (\cref{app:scaling}).
  \item \textbf{Avoiding late readout over-constraint and compute overhead:} Forcing $\mathrm{L1}$ to directly predict surface next-token logits late in training over-constrains a shallow layer meant to feed deeper compositional blocks. At 60B ($90\text{k}$ steps), annealing LLAL over $T_{\text{aux}} = 10\text{k}$ matches a $40\text{k}$ window on validation loss ($\Delta = -0.0235$ vs.\ $-0.0241$~nats) while outperforming $40\text{k}$ by $\mathbf{+3.41\text{ pp}}$ on in-framework 5-shot MMLU ($55.55\%$ vs.\ $52.14\%$; \cref{app:setup,app:scaling}). A $4{,}000$-step window ($T_{\text{aux}} = 4\text{k}$) requires $< 0.4\%$ extra training FLOPs on our large-scale 60B-2T and 180B runs (\cref{app:scaling}).
\end{enumerate}

\subsection{Computation Efficiency Scaling Law}
\label{sec:ladder}

\begin{table*}[t]
  \caption{\textbf{LLAL consistently lowers validation loss and improves downstream accuracy across training horizons and model scales.} Standardized 8-benchmark \texttt{lm-eval} accuracy ($\%$, $\uparrow$; HumanEval: greedy $\text{pass@1}$), 8-task mean ($\%$, $\uparrow$), and endpoint validation loss $\mathcal{L}_{\text{val}}$ ($\Delta\mathcal{L}_{\text{val}}$ vs.\ baseline, nats/token, $\downarrow$). Active non-embedding parameters: $1.11\text{B}$ at 60B ($\mathrm{TPP} \approx 255$ and $1{,}695$) and $3.13\text{B}$ at 180B ($\mathrm{TPP} \approx 272$). Paired bootstrap CIs and alternative optimizers appear in \cref{app:setup,app:derivations}.}
  \label{tab:downstream}
  \vskip 0.06in
  \centering
  \resizebox{\textwidth}{!}{%
  \begin{tabular}{@{}llrrrrrrrrrr@{}}
    \toprule
    Pretraining Regime & Model Variant ($T_{\text{aux}}$) & $\mathcal{L}_{\text{val}}\;(\Delta\mathcal{L}_{\text{val}}, \downarrow)$ & MMLU & MMLU-Pro & GSM8K & MATH-500 & BBH & HellaSwag & CSQA & HumanEval & 8-Task Avg ($\uparrow$) \\
    \midrule
    \multirow{2}{*}{\shortstack[l]{60B Standard\\($283\text{B}$ tok, $90\text{k}$ steps)}}
      & \texttt{Baseline} & $1.7251\;\phantom{(+0.0000)}$ & $51.74$ & $22.02$ & $33.28$ & $18.80$ & $32.97$ & $75.88$ & $51.76$ & $20.12$ & $38.32$ \\
      & \textbf{\texttt{LLAL} (ours, $10\text{k}$)} & $\mathbf{1.7016\;(-0.0235)}$ & $\mathbf{55.57}$ & $\mathbf{24.28}$ & $\mathbf{36.85}$ & $\mathbf{19.40}$ & $\mathbf{35.06}$ & $\mathbf{77.17}$ & $\mathbf{61.75}$ & $\mathbf{23.17}$ & $\mathbf{41.66}$ \\
    \midrule
    \multirow{2}{*}{\shortstack[l]{60B Overtrained\\($1.88\text{T}$ tok, $299\text{k}$ steps)}}
      & \texttt{Baseline-2T} & $1.5736\;\phantom{(+0.0000)}$ & $62.23$ & $29.92$ & $52.01$ & $24.40$ & $45.94$ & $81.31$ & $65.68$ & $32.93$ & $49.30$ \\
      & \textbf{\texttt{LLAL-2T} (ours, $4\text{k}$)} & $\mathbf{1.5437\;(-0.0299)}$ & $\mathbf{65.87}$ & $\mathbf{35.24}$ & $\mathbf{55.72}$ & $\mathbf{27.20}$ & $\mathbf{47.98}$ & $\mathbf{82.35}$ & $\mathbf{69.12}$ & $\mathbf{34.15}$ & $\mathbf{52.20}$ \\
    \midrule
    \multirow{2}{*}{\shortstack[l]{180B WSD\\($849\text{B}$ tok, $135\text{k}$ steps)}}
      & \texttt{180B Baseline} & $1.5575\;\phantom{(+0.0000)}$ & $61.96$ & $33.77$ & $52.24$ & $27.80$ & $49.27$ & $81.80$ & $64.70$ & $29.88$ & $50.18$ \\
      & \textbf{\texttt{180B LLAL} (ours, $4\text{k}$)} & $\mathbf{1.5358\;(-0.0217)}$ & $\mathbf{65.05}$ & $\mathbf{35.45}$ & $\mathbf{59.06}$ & $27.80$ & $\mathbf{49.35}$ & $\mathbf{83.16}$ & $\mathbf{66.42}$ & $\mathbf{37.20}$ & $\mathbf{52.94}$ \\
    \bottomrule
  \end{tabular}%
  }
  \vskip -0.08in
\end{table*}

We quantify computation efficiency across a five-scale top-$8/768$ MoE scaling law ($5.51\text{B}$--$45.29\text{B}$ stored and $0.13\text{B}$--$0.91\text{B}$ active non-embedding parameters; \cref{fig:hero}b, \cref{app:scaling}). Every scale trains at a fixed token-to-parameter ratio of $\mathbf{\mathrm{TPP} = 500}$~\textbf{tokens per active non-embedding parameter} ($65.6\text{B}$--$455.1\text{B}$ tokens, or $10.0$--$11.9$ tokens per stored parameter) with $T_{\text{aux}} = 2{,}000$ LLAL steps, paired across all five scales at one seed and replicated on the three smallest scales ($5.5\text{B}$--$19.4\text{B}$) at a second seed. Across all scales and seeds on Held-out Validation ($1.00\text{B}$ tokens, $122{,}112$ packed $8\text{K}$ sequences), LLAL consistently shifts the loss--compute curve downward: fitting $L(C) = A C^{-\alpha}$ over total training compute $C$ in PFLOP/s-days ($8.64 \times 10^{19}$ FLOPs, charging all LLAL FLOPs) gives $L_{\text{Base}}(C) = 2.329 \times C^{-0.075}$ versus $L_{\text{LLAL}}(C) = 2.290 \times C^{-0.075}$. Comparing compute at the largest baseline's fitted loss yields a $\mathbf{1.20\times}$ gain in computation efficiency ($1.18\times$--$1.22\times$ across additional held-out corpora, offset power-law, leave-one-scale-out, and second-seed refits; \cref{app:scaling}).

\subsection{Large-Scale Results Across Scales and Horizons}
\label{sec:largescale}

\cref{tab:downstream} reports standardized 8-benchmark \texttt{lm-eval} evaluations (\cref{app:setup}) across three large-scale regimes:
\begin{itemize}
  \item \textbf{60B Standard ($283\text{B}$ tokens, $90\text{k}$ steps, $\mathrm{TPP} \approx 255$):} $10\text{k}$-step LLAL lowers validation loss by $-0.0235$~nats, improves all eight benchmarks ($+3.34$~pp 8-task mean; $+3.83$~pp MMLU, $+3.57$~pp GSM8K, $+9.99$~pp CSQA), substantially reduces early $\operatorname{MaxVio}$/$\operatorname{MinVio}$ imbalance without modifying routing (\cref{app:scaling}), and makes $\mathrm{L1}$--$\mathrm{L2}$ causally essential ($-29.71$~pp MMLU when zero-masked; \cref{fig:collapse}b), with similar gains under alternative optimizers (\cref{app:derivations}).
  \item \textbf{60B Overtrained ($1.88\text{T}$ tokens, $299\text{k}$ steps, $\mathrm{TPP} \approx 1{,}695$):} Even under $6.6\times$ longer training with $\epsilon = 10^{-12}$---where $\mathrm{L2}$--$\mathrm{L5}$ partially regain late gradients while $\mathrm{L1}$ stays dead in \texttt{Baseline-2T}---a $4\text{k}$-step LLAL window (<$0.4\%$ FLOPs; \cref{app:scaling}) lowers validation loss by $-0.0299$~nats and lifts the 8-task mean by $+2.90$~pp ($+3.64$~pp MMLU, $+5.32$~pp MMLU-Pro, $+3.71$~pp GSM8K).
  \item \textbf{180B WSD ($849\text{B}$ tokens, $135\text{k}$ steps, $\mathrm{TPP} \approx 272$):} Under a $135\text{k}$-step WSD schedule, $4\text{k}$-step LLAL (<$0.4\%$ FLOPs) lowers validation loss by $-0.0217$~nats, lifts the 8-task mean by $+2.76$~pp ($+3.09$~pp MMLU, $+6.82$~pp GSM8K, $+7.32$~pp HumanEval), eliminates mid-training $\operatorname{MaxVio}$ spikes (\cref{app:scaling}), and turns $\mathrm{L1}$--$\mathrm{L5}$ from functionally inactive ($-0.56$~pp) into foundational capacity ($-38.73$~pp; \cref{fig:collapse}b).
\end{itemize}

\section{Analysis: Why Early Experts Die and How LLAL Rescues Them}
\label{sec:mechanism}

\begin{figure*}[t]
  \centering
  \includegraphics[width=\textwidth]{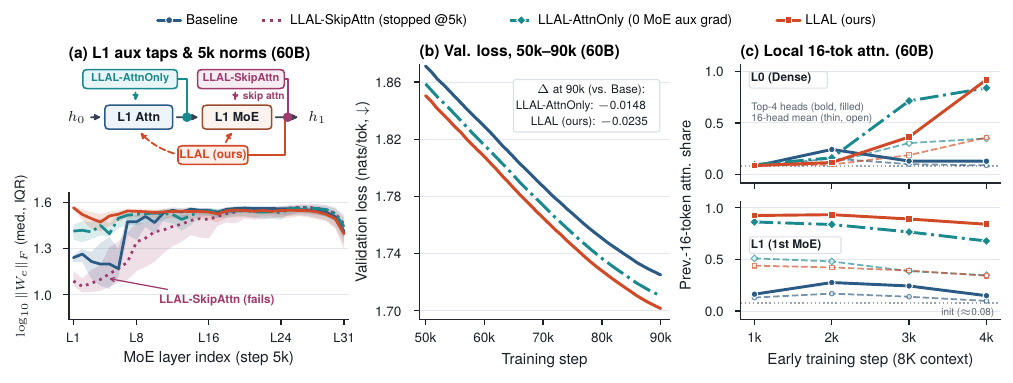}
  \caption{\textbf{Sublayer dissections on 60B ($283\text{B}$ tokens, $90\text{k}$ steps, $8\text{K}$ sequence length, $T_{\text{aux}} = 10\text{k}$) show that LLAL rescues MoEs by localizing early attention.} \textbf{(a)} Auxiliary gradient taps at $\mathrm{L1}$ (solid: forward path; dashed/dotted arrows: backward auxiliary gradients) and step-$5\text{k}$ expert norms ($\log_{10}\|W_e\|_F$, median and IQR): bypassing $\mathrm{L1}$ attention (\texttt{LLAL-SkipAttn}) collapses worse than \texttt{Baseline}, whereas supervising $\mathrm{L1}$ attention alone with \emph{zero} auxiliary gradient to MoE experts (\texttt{LLAL-AttnOnly}) rescues all 31 MoE layers. \textbf{(b)} Validation loss ($50\text{k}$--$90\text{k}$, $\downarrow$): full LLAL achieves a $1.59\times$ larger loss reduction than \texttt{LLAL-AttnOnly} ($-0.0235$ vs.\ $-0.0148$~nats) without intra-block hooks. \textbf{(c)} Attention mass on the $16$ preceding tokens ($1 \le q - k \le 16$; bold/filled: top-4 local heads; thin dashed/open: 16-head mean; dotted: initialization $\approx 0.08$): LLAL and \texttt{LLAL-AttnOnly} localize top-4 $\mathrm{L1}$ heads ($86\%$--$93\%$) by step $1\text{k}$ and cascade to dense $\mathrm{L0}$ by $3\text{k}$--$4\text{k}$, whereas \texttt{Baseline} remains dispersed.}
  \label{fig:starvation}
  \vskip -0.06in
\end{figure*}

\begin{table*}[t]
  \caption{\textbf{60B diagnostic mechanism probes versus our proposed \texttt{LLAL} method ($283.1\text{B}$ tokens, $90\text{k}$ steps, $8\text{K}$ context, AdamW $\epsilon = 10^{-8}$).} Standardized 8-benchmark \texttt{lm-eval} accuracy ($\%$, $\uparrow$) and $\Delta\mathcal{L}_{\text{val}}$ vs.\ \texttt{Baseline} (nats/token, $\downarrow$). Middle rows are diagnostic probes testing \emph{why} early experts die and how LLAL acts (\texttt{LLAL-SkipAttn}, stopped at $5\text{k}$; \texttt{LLAL-AttnOnly}, isolating LLAL's attention pathway; and zero-loss \texttt{Early-SWA-16}); standard block-output \textbf{\texttt{LLAL} (ours)} delivers the best overall downstream performance without intra-block or mask surgery (bold: best summary metrics).}
  \label{tab:mechanism}
  \vskip 0.05in
  \centering
  \resizebox{\textwidth}{!}{%
  \begin{tabular}{@{}llllrrrrrrrrrrr@{}}
    \toprule
    Role & 60B Run & Early $\mathrm{L1}$ Intervention ($0 \to T$) & $\mathrm{L1}$--$\mathrm{L6}$ Norms & $\Delta\mathcal{L}_{\text{val}}\,(\downarrow)$ & MMLU & MMLU-Pro & GSM8K & MATH-500 & BBH & HellaSwag & CSQA & HumanEval & 8-Task Avg ($\uparrow$) \\
    \midrule
    Reference & \texttt{Baseline} & None (full $8\text{K}$ causal attn) & Collapsed & $0.0000$ & $51.74$ & $22.02$ & $33.28$ & $18.80$ & $32.97$ & $75.88$ & $51.76$ & $20.12$ & $38.32$ \\
    \midrule
    \multirow{3}{*}{\shortstack[l]{Diagnostic\\probes}}
      & \texttt{LLAL-SkipAttn} & Aux to $\mathrm{L1}$ MoE, skip $\mathrm{L1}$ Attn (@$5\text{k}$) & Collapsed & --- & --- & --- & --- & --- & --- & --- & --- & --- & --- \\
      & \texttt{LLAL-AttnOnly} & Aux after $\mathrm{L1}$ Attn ($0$ MoE grad, $10\text{k}$) & Healthy & $-0.0148$ & $56.32$ & $26.99$ & $37.91$ & $18.20$ & $37.37$ & $76.30$ & $57.99$ & $21.95$ & $41.63$ \\
      & \texttt{Early-SWA-16} & $\mathrm{L1}$ SWA $W{=}16$ ($0$ aux loss, $4\text{k}$) & Healthy & $\mathbf{-0.0249}$ & $53.01$ & $22.66$ & $36.24$ & $20.60$ & $35.03$ & $76.70$ & $54.55$ & $18.90$ & $39.71$ \\
    \midrule
    \textbf{Proposed} & \textbf{\texttt{LLAL} (ours)} & Aux after $\mathrm{L1}$ block ($10\text{k}$) & Healthy & $-0.0235$ & $55.57$ & $24.28$ & $36.85$ & $19.40$ & $35.06$ & $77.17$ & $61.75$ & $23.17$ & $\mathbf{41.66}$ \\
    \bottomrule
  \end{tabular}%
  }
  \vskip -0.06in
\end{table*}

We next examine which sublayer LLAL acts through (\cref{sec:dissection}), trace early expert death to attention starvation and Pre-Norm dilution (\cref{sec:rootcause}), verify this root cause via temporary SWA probes (\cref{sec:swa}), and quantify LLAL's whole-network effective-depth gain (\cref{sec:effective_depth}).

\subsection{Sublayer Dissection: Attention Drives the Rescue}
\label{sec:dissection}

LLAL was motivated as a direct way to feed task gradients to $\mathrm{L1}$, yet $\mathrm{L1}$ contains both an attention module and a sparse MoE module. Does LLAL rescue early layers by training $\mathrm{L1}$'s routed experts directly, or by shaping $\mathrm{L1}$'s attention outputs first? Two diagnostic 60B dissections answer this question (\cref{fig:starvation}a, \cref{tab:mechanism}):

\textbf{Supervising $\mathrm{L1}$ MoE while bypassing $\mathrm{L1}$ attention fails (\texttt{LLAL-SkipAttn}).} Routing LLAL's gradient through $\mathrm{L1}$'s MoE sublayer and preceding trunk while skipping $\mathrm{L1}$'s attention fails completely: by step $5{,}000$, shallow expert norms collapse even more severely than in \texttt{Baseline} (\cref{fig:starvation}a). Direct auxiliary gradients on $\mathrm{L1}$'s experts cannot save them when $\mathrm{L1}$ attention provides no meaningful local context.

\textbf{Supervising $\mathrm{L1}$ attention alone rescues the MoE stack (\texttt{LLAL-AttnOnly}), while full LLAL performs best.} Conversely, attaching LLAL immediately \emph{after} $\mathrm{L1}$'s attention---so $\mathrm{L1}$'s MoE experts receive \emph{exact zero} auxiliary gradient---prevents norm collapse across \emph{all} 31 MoE layers (\cref{fig:starvation}a). Under unchanged standard AdamW ($\epsilon = 10^{-8}$, weight decay $0.1$), resisting weight decay through $90\text{k}$ steps confirms sustained primary-loss gradients above $\epsilon$ (\cref{app:derivations}) and lifts the 8-task mean from $38.32\%$ to $41.63\%$ (\cref{tab:mechanism}). While \texttt{LLAL-AttnOnly} proves that LLAL acts primarily through $\mathrm{L1}$ attention, standard block-output LLAL remains strictly preferable in practice: tapping $\mathbf{h}^{(1)}$ needs no intra-block hooks into fused attention kernels, jointly trains $\mathrm{L1}$'s routed experts alongside $\mathrm{L1}$ attention, and achieves a $\mathbf{1.59\times}$ larger validation-loss reduction ($-0.0235$ vs.\ $-0.0148$~nats; \cref{fig:starvation}b) with stronger overall downstream accuracy ($41.66\%$, including $+3.76$~pp CSQA and $+1.22$~pp HumanEval).

\subsection{Root Cause: Attention Starvation and Pre-Norm Gradient Dilution}
\label{sec:rootcause}

Tracking per-head early attention patterns (\cref{fig:starvation}c; all 16 heads across window sizes $K \in \{1, 2, 4, 8, 16\}$ in \cref{app:attention}) alongside Pre-Norm backward scaling reveals a three-stage failure loop---and how LLAL breaks it:

\textbf{1.\ Dispersed early attention starves shallow experts of local context.} On $8{,}192$-token training sequences ($S = 8{,}192$), near-uniform initial causal softmax spreads attention across thousands of preceding tokens, placing only $O(W/S) \ll 1$ probability mass on a local $W$-token neighborhood. Across steps $1\text{k}$--$4\text{k}$, \texttt{Baseline} keeps $0/16$ heads in $\mathrm{L0}$ and $\mathrm{L1}$ above $50\%$ mass on the $16$ preceding key positions $k$ ($1 \le q - k \le 16$ for query position $q$; top-4 $\mathrm{L1}$ heads peak at $0.28$ then drop to $0.15$; \cref{fig:starvation}c). By contrast, LLAL and \texttt{LLAL-AttnOnly} drive $5/16$ and $9/16$ $\mathrm{L1}$ heads above $0.5$ by step $1{,}000$ (top-4 mean $0.93$ and $0.86$), cascading to dense $\mathrm{L0}$ by steps $3\text{k}$--$4\text{k}$ ($0.92$ and $0.84$). Deprived of local multi-token context from attention, baseline shallow experts can only fit context-free token-wise mappings---functions that deeper blocks easily replicate along the residual stream and supersede (\cref{app:scaling}).

\begin{figure*}[t]
  \centering
  \includegraphics[width=\textwidth]{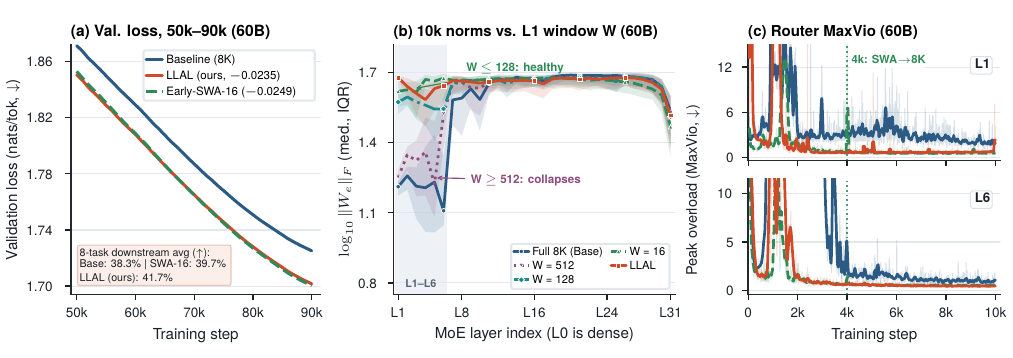}
  \caption{\textbf{Temporary sliding-window attention (SWA) probes on $\mathrm{L1}$ verify attention starvation on 60B ($283\text{B}$ tokens, $90\text{k}$ steps; LLAL $T_{\text{aux}} = 10\text{k}$).} \textbf{(a)} Validation loss ($50\text{k}$--$90\text{k}$, nats/token, $\downarrow$) when restricting $\mathrm{L1}$ to $W = 16$ SWA over steps $0$--$4\text{k}$ before restoring $8\text{K}$ attention (\texttt{Early-SWA-16}): forcing early local context prevents collapse ($\Delta = -0.0249$~nats), though hard-windowing all 16 heads lags LLAL by $-1.95$~pp across the 8 downstream tasks ($39.71\%$ vs.\ $\mathbf{41.66\%}$). \textbf{(b)} Step-$10\text{k}$ expert norms ($\log_{10}\|W_e\|_F$) across $10\text{k}$-step $\mathrm{L1}$ SWA width probes $W \in \{16, 128, 512, 8192\}$: narrow windows ($W \le 128$) keep $\mathrm{L1}$--$\mathrm{L6}$ healthy, whereas $W \ge 512$ collapses like full $8\text{K}$ attention. \textbf{(c)} Peak router overload ($\operatorname{MaxVio}$, $\downarrow$; $0$ = uniform; colors as in \textbf{a}, y-axis zoomed to steady-state range) in $\mathrm{L1}$ and $\mathrm{L6}$ ($0$--$10\text{k}$): both LLAL and \texttt{Early-SWA-16} suppress early spikes and remain stable after $4\text{k} \to 8\text{K}$.}
  \label{fig:swa}
  \vskip -0.07in
\end{figure*}

\textbf{2.\ Deeper-layer takeover and Pre-Norm $O(1/\|\mathbf{h}\|_2)$ gradient dilution.} Two coupled effects explain why $\mathrm{L1}$'s gradient plunges in \cref{fig:collapse}c while $\mathrm{L14}$ stays flat. First, once mid-depth blocks ($\mathrm{L7}+$) form contextual representations and take over lexical prediction, the primary gradient becomes nearly orthogonal to $\mathrm{L1}$'s context-free writes while remaining aligned with $\mathrm{L14}$. Second, because every downstream Pre-Norm consumer $m > \ell$ (and $\mathrm{Norm}_{\text{final}}$) normalizes $\mathbf{h}$ by $\mathrm{RMS}(\mathbf{h}) = \|\mathbf{h}\|_2 / \sqrt{d}$ via $\tilde{\mathbf{h}} = \mathbf{g} \odot \mathbf{h} / \mathrm{RMS}(\mathbf{h})$, expanding $\|\mathbf{h}^{(m)}\|_2$ attenuates backward gradients through consumer $m$'s Jacobian:
\begin{equation}
  J(\mathbf{h}) = \frac{\partial \mathrm{RMSNorm}(\mathbf{h})}{\partial \mathbf{h}} = \frac{\operatorname{diag}(\mathbf{g})}{\mathrm{RMS}(\mathbf{h})}\!\left(I - \frac{\mathbf{h}\mathbf{h}^\top}{\|\mathbf{h}\|_2^2}\right),
  \label{eq:rmsnorm_jac}
\end{equation}
so $J(\mathbf{h}^{(m)})^\top \propto 1/\|\mathbf{h}^{(m)}\|_2$. Acting on the shared trunk, this suppresses dense and sparse shallow branches alike---explaining the $830\times$ drop in $\mathrm{L1}$'s shared expert (\cref{fig:collapse}c).

\textbf{3.\ Sparse routing turns shallow dilution into expert death---which LLAL prevents.} While shared FFNs update on $100\%$ of tokens (keeping $\sqrt{\hat{v}} > \epsilon$), top-$K$-of-$E$ routing dispatches only $f = K/E \approx 1\%$ of tokens per expert, reducing routed $\sqrt{\hat{v}}$ by an additional $\sqrt{KE}/\beta \approx 31\times$ to $E/\beta \approx 307\times$ ($30$--$100\times$ empirically; \cref{app:derivations}). Context-free inputs also trigger unstable early token-to-expert routing (router churn over steps $1\text{k}$--$2\text{k}$; \cref{app:controls}), while SwiGLU's three-matrix product $\mathbf{y}_i(\mathbf{x}) = W_{\text{down}}(\operatorname{SiLU}(W_{\text{gate}}\mathbf{x}) \odot W_{\text{up}}\mathbf{x})$ compounds shrinking weights ($\alpha < 1$) into $O(\alpha^3)$ forward and $O(\alpha^2)$ gradient damping. In short, early routed experts die while waiting for lower-layer attention to form local signals. Supplying a direct next-token loss at $\mathrm{L1}$ over $0$--$T_{\text{aux}}$ via LLAL bypasses downstream $1/\|\mathbf{h}^{(m)}\|_2$ dilution, rapidly localizes $\mathrm{L0}$--$\mathrm{L1}$ attention before mid-depth takeover, and wires $\mathrm{L1}$--$\mathrm{L6}$ into the network so normal backpropagation sustains them once LLAL is removed.

\subsection{Verifying Starvation via Temporary SWA}
\label{sec:swa}

\begin{figure*}[t]
  \centering
  \includegraphics[width=\textwidth]{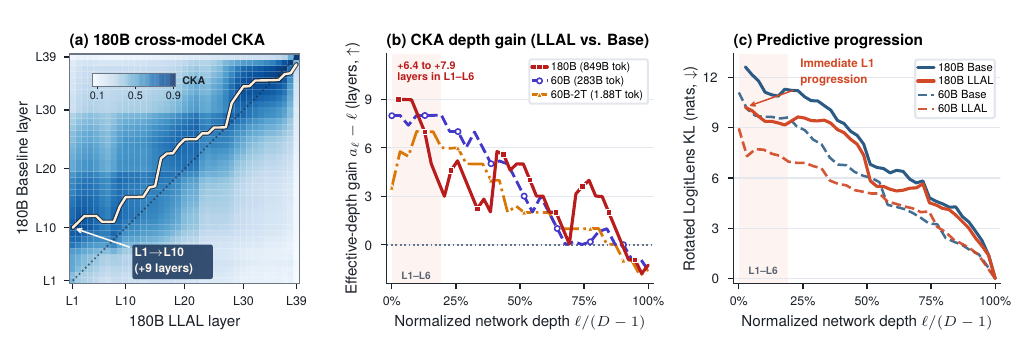}
  \caption{\textbf{LLAL unlocks immediate shallow representation progression and reclaims $6$--$9$ layers of effective depth across scales.} \textbf{(a)} Cross-model Linear CKA similarity matrix between 180B \texttt{Baseline} and 180B LLAL (MoE layers $\mathrm{L1}$--$\mathrm{L39}$, $849\text{B}$ tokens, $135\text{k}$ steps, $T_{\text{aux}} = 4\text{k}$): top-5 matched \texttt{Baseline} depth $a_\ell$ (cream curve) maps LLAL $\mathrm{L1}$ directly to \texttt{Baseline} $\mathrm{L10}$ ($+9.0$ layers). \textbf{(b)} Effective-depth gain $a_\ell - \ell$ (layers, $\uparrow$; LLAL minus \texttt{Baseline}) vs.\ normalized depth $\ell/(D-1)$ across 180B ($\mathrm{L1}$--$\mathrm{L39}$, $135\text{k}$ steps), 60B ($\mathrm{L0}$--$\mathrm{L31}$, $283\text{B}$ tokens, $90\text{k}$ steps, $T_{\text{aux}} = 10\text{k}$), and 60B-2T ($\mathrm{L0}$--$\mathrm{L31}$, $1.88\text{T}$ tokens, $299\text{k}$ steps, $T_{\text{aux}} = 4\text{k}$; 180B captures start at $\mathrm{L1}$): LLAL advances $\mathrm{L1}$--$\mathrm{L6}$ (shaded) by $+6.4$ to $+7.9$ layers. \textbf{(c)} Procrustes Rotated LogitLens $\mathrm{KL}(\text{final}\,\Vert\,\text{layer})$ (nats, $\downarrow$): LLAL eliminates \texttt{Baseline}'s stagnant early plateau.}
  \label{fig:cka_depth}
  \vskip -0.07in
\end{figure*}

Our attention-starvation diagnosis makes a direct, testable prediction: if early experts die because $\mathrm{L1}$ attention fails to provide local context during the initial critical window, then forcing $\mathrm{L1}$ attention to attend locally over the first few thousand steps without an auxiliary loss should likewise prevent early-layer collapse. We test this on 60B by applying a $W = 16$ causal SWA mask solely to $\mathrm{L1}$ over steps $0$--$4{,}000$ before restoring full $8{,}192$-token attention (\texttt{Early-SWA-16}; \cref{fig:swa}, \cref{tab:mechanism}). \texttt{Early-SWA-16} suppresses early $\mathrm{L1}$/$\mathrm{L6}$ $\operatorname{MaxVio}$ spikes (\cref{fig:swa}c), keeps expert norms healthy across all 31 MoE layers (\cref{fig:swa}b), and lowers validation loss by $-0.0249$~nats (\cref{fig:swa}a). Sweeping $\mathrm{L1}$'s window width across $W \in \{16, 128, 512, 8192\}$ (\cref{fig:swa}b) reveals a sharp locality threshold: narrow windows ($W \le 128$) rescue shallow layers, whereas $W \ge 512$ still disperses early attention and collapses like full $8\text{K}$ attention.

At the same time, \texttt{Early-SWA-16} highlights why LLAL is a better general solution than hard attention windowing. Although restricting all 16 $\mathrm{L1}$ heads to 16 tokens fits local token statistics well enough to reach low validation loss ($-0.0249$ vs.\ $-0.0235$~nats), hard-masking \emph{every} head sacrifices early global context and hurts downstream transfer---trailing LLAL by $\mathbf{1.95\text{ pp}}$ across the 8 benchmarks ($39.71\%$ vs.\ $\mathbf{41.66\%}$; $-2.56$~pp MMLU, $-7.20$~pp CSQA, $-4.27$~pp HumanEval; cf.\ \citealp{liu2023samepretraining}). Requiring no mask surgery or window-size tuning, LLAL softly induces $5$--$9$ local heads while preserving global heads (\cref{fig:starvation}c, \cref{app:attention}) and directly aligns shallow routed capacity with next-token prediction.

\subsection{Reclaiming Whole-Network Effective Depth}
\label{sec:effective_depth}

Rescuing early layers via LLAL reshapes representation progression across the entire Transformer stack rather than merely activating an isolated shallow block (\cref{fig:cka_depth}). We apply two complementary diagnostics on held-out validation tokens (\cref{app:scaling}). First, we measure which layer $a_\ell$ of the matched \texttt{Baseline} model produces representations most similar to layer $\ell$ of an LLAL-trained model under rotation-invariant unbiased Linear CKA \cite{kornblith2019cka} ($a_\ell$: top-5 CKA-weighted \texttt{Baseline} layer centroid); $a_\ell - \ell > 0$ means LLAL layer $\ell$ has already reached a representational stage that \texttt{Baseline} only attains $a_\ell - \ell$ layers deeper. Second, we measure how close each layer is to the model's final next-token distribution after aligning coordinate bases via an orthogonal Procrustes rotation (Rotated LogitLens $\mathrm{KL}(\text{final}\,\Vert\,\text{layer})$; \citealp{nostalgebraist2020logitlens,belrose2023tunedlens}), where lower KL indicates closer alignment to final logits.

At 180B (\cref{fig:cka_depth}a), where $\mathrm{L1}$--$\mathrm{L5}$ are dead in \texttt{Baseline}, LLAL's $\mathrm{L1}$ already matches \texttt{Baseline} $\mathrm{L10}$ ($a_1 - 1 = +9.0$ layers). Across model scales and training horizons (\cref{fig:cka_depth}b), LLAL advances $\mathrm{L1}$--$\mathrm{L6}$ by $+7.8$ layers at 180B, $+7.9$ layers at 60B, and $+6.4$ layers even after $1.88\text{T}$ tokens (60B-2T). Consistently, Rotated LogitLens curves (\cref{fig:cka_depth}c) show \texttt{Baseline} stalling across its early prefix on a flat high-KL plateau, whereas LLAL drops immediately at $\mathrm{L1}$ ($-2.41$~nats at 180B; $-2.81$~nats at 60B). By rescuing shallow contextualization during the first few thousand steps, LLAL reclaims $6$--$9$ layers of effective depth across the stack---with PopQA ablations (\cref{app:popqa}) indicating that local $n$-gram composition and rare-entity recall form one concrete facet of these early features while freeing deeper layers for reasoning and code (\cref{tab:downstream}).

\section{Related Work}
\label{sec:related}

\textbf{MoE load balancing, specialization, and depth utilization.} Prior MoE work focuses largely on intra-layer load balancing \cite{shazeer2017outrageously,lepikhin2021gshard,fedus2022switch,wang2024auxfree,su2026qb} and diversity regularizers \cite{chi2022representation,shen2023moduleformer,guo2025advancing,synergistic2026,myth2026,sdmoe2026}; we show that entire lower routed banks die silently even under balanced routing unless early attention forms local context. Dense-LLM depth studies primarily examine upper-layer Pre-Norm dilution \cite{men2024shortgpt,gromov2025unreasonable,sun2025curse,csordas2025depth,muhtar2026sparsity}, whereas we link Pre-Norm dilution and $K/E$ sparsity to \emph{lower}-layer MoE collapse and resolve it via LLAL.

\textbf{Optimizer floors and orthogonalized updates.} Steady-state AdamW norms balance adaptive updates against decoupled weight decay \cite{vanlaarhoven2017l2,loshchilov2019decoupled,kosson2024rotational,wang2024adamw,defazio2025gradients}, alongside $\epsilon$-sensitivity \cite{molybog2023theory,wortsman2023smallscale,everett2024scaling,zhao2024deconstructing} and orthogonalized steps \cite{jordan2024muon,liu2025muon}; optimizer floors govern whether starved experts shrink, whereas LLAL restores functional use.

\textbf{Intermediate supervision and locality curricula.} Deep supervision and early-exit models retain auxiliary heads throughout training for adaptive inference \cite{szegedy2015going,lee2015deeply,alrfou2019character,schuster2022calm,zhang2024draft,elhoushi2024layerskip}, whereas LLAL acts solely during an initial critical period \cite{achille2019critical,frankle2020early} and removes all auxiliary parameters thereafter. Unlike all-layer sequence curricula \cite{zhu2025skyladder} or permanent SWA \cite{beltagy2020longformer,jiang2023mistral}, \texttt{Early-SWA-16} masks only $\mathrm{L1}$ for $4{,}000$ steps on $8\text{K}$ sequences as a zero-loss probe.

\section{Limitations and Conclusion}
\label{sec:conclusion}

\textbf{Limitations.} Controlled dissections use a Pre-Norm MLA backbone on $8{,}192$-token sequences; mapping how sequence length, alternative attention mechanisms, and pure-dense scaling interact with LLAL and $T_{\text{aux}}$ remains future work. Our CKA and PopQA analyses measure representational progression and predictive reliance rather than strict feature localization (\cref{app:scaling,app:popqa}), and 60B--180B multi-seed runs were compute-bounded (\cref{app:setup}).

\textbf{Conclusion.} Sparse MoE pretraining can silently waste entire lower-layer routed-expert banks behind smooth loss curves and balanced routing. Applying LLAL briefly at $\mathrm{L1}$ (<$0.4\%$ extra FLOPs at scale, zero inference cost) rescues early expert utilization, yields $1.20\times$ computation efficiency under a five-scale $\mathrm{TPP} = 500$ scaling law, significantly improves router load balance, and reclaims $6$--$9$ layers of effective depth up to 180B and $1.88\text{T}$ tokens---showing that early MoE survival hinges on catalyzing local attention before deeper blocks dilute shallow pathways.

\clearpage

\section*{AI Use Statement}

Large language model assistants were used for literature search, plotting and audit scripts, manuscript drafting and copy-editing, and internal verification. Figures and tables were generated programmatically from primary training and evaluation outputs; the authors take full responsibility for the manuscript.

\section*{Impact Statement}

This paper presents work whose goal is to advance the field of Machine Learning by diagnosing pretraining failure modes and improving parameter and compute efficiency in sparse Mixture-of-Experts language models. More effective use of instantiated model capacity during pretraining can reduce the compute and energy required to reach a target capability; other potential societal consequences are shared generally with advances in foundation-model pretraining, none of which require specific emphasis here.

\bibliography{refs}
\bibliographystyle{icml2027}

\newpage
\appendix
\crefalias{section}{appendix}
\crefalias{subsection}{appendix}
\onecolumn
\makeatletter\setlength{\@fptop}{0pt}\makeatother

\section{Architectural Specifications and Evaluation Protocols}
\label{app:setup}

\subsection{Exact Parameter Breakdown of the 60B and 180B Architectures}

All primary models use a Pre-Norm Transformer backbone with Multi-Head Latent Attention (MLA) \cite{deepseekai2024v2,deepseekai2024v3}, rotary position embeddings, $\mathrm{RMSNorm}$, an initial dense SwiGLU block at $\mathrm{L0}$, and fine-grained top-$8/768$ SwiGLU MoE blocks with one always-active shared expert across $\mathrm{L1}$--$\mathrm{L}_{D-1}$. Input and output vocabulary sizes are $257{,}792$ (60B) and $258{,}048$ (180B, padded for tensor parallelism), with untied input embeddings and output projection heads. \cref{tab:app_model_sizes} reports the exact integer parameter breakdown audited directly from distributed checkpoint shard manifests. Active non-embedding parameters follow $\text{non-embedding} - \text{routed} + \frac{8}{768}\text{routed}$, evaluating to $1.109\text{B}$ for the 60B family and $3.126\text{B}$ for the 180B family (in our scaling-law accounting in \cref{app:scaling}, \emph{active non-embedding matrix parameters} exclude tiny $1\text{D}$ $\mathrm{RMSNorm}$ gain vectors and non-gradient router biases, differing by $<0.01\%$). Neither checkpoint index retains any auxiliary-head tensors once the initial LLAL window $T_{\text{aux}}$ ends.

\begin{table}[!htbp]
  \caption{\textbf{Exact integer parameter breakdown of the primary 60B ($D=32$, $\mathrm{L1}$--$\mathrm{L31}$ MoE) and 180B ($D=40$, $\mathrm{L1}$--$\mathrm{L39}$ MoE) architectures.} Router load-balancing biases ($31 \times 768 = 23{,}808$ at 60B; $39 \times 768 = 29{,}952$ at 180B) are non-gradient buffers and are listed separately.}
  \label{tab:app_model_sizes}
  \vskip 0.08in
  \centering
  \small
  \begin{tabular}{@{}lrr@{}}
    \toprule
    Component & 60B Family ($D=32$, $d=1536$) & 180B Family ($D=40$, $d=2560$) \\
    \midrule
    Input token embedding & $395{,}968{,}512$ & $660{,}602{,}880$ \\
    Untied output projection head ($W_{\text{lm}}$) & $395{,}968{,}512$ & $660{,}602{,}880$ \\
    Routed MoE experts ($768$/layer, $\mathrm{L1}$--$\mathrm{L}_{D-1}$) & $56{,}170{,}119{,}168$ & $176{,}664{,}084{,}480$ \\
    Shared MoE experts ($1$/layer, $\mathrm{L1}$--$\mathrm{L}_{D-1}$) & $73{,}138{,}176$ & $153{,}354{,}240$ \\
    MLA attention (including fused $\mathrm{RMSNorm}$s) & $393{,}240{,}576$ & $1{,}002{,}762{,}240$ \\
    Router linear weights ($W_r$) & $36{,}569{,}088$ & $76{,}677{,}120$ \\
    Initial dense FFN ($\mathrm{L0}$, including fused $\mathrm{RMSNorm}$) & $21{,}235{,}200$ & $53{,}086{,}720$ \\
    Remaining $\mathrm{RMSNorm}$ gain parameters & $98{,}304$ & $204{,}800$ \\
    \midrule
    \textbf{Total trainable parameters} & $\mathbf{57{,}486{,}337{,}536}$ ($57.49\text{B}$) & $\mathbf{179{,}271{,}375{,}360}$ ($179.27\text{B}$) \\
    \textbf{Non-embedding parameters} (excl.\ embed \& $W_{\text{lm}}$) & $\mathbf{56{,}694{,}400{,}512}$ ($56.69\text{B}$) & $\mathbf{177{,}950{,}169{,}600}$ ($177.95\text{B}$) \\
    \textbf{Active non-embedding parameters} (top-$8/768$) & $\mathbf{1{,}109{,}386{,}752}$ ($1.11\text{B}$) & $\mathbf{3{,}126{,}336{,}000}$ ($3.13\text{B}$) \\
    \midrule
    Non-gradient router bias buffers & $23{,}808$ & $29{,}952$ \\
    Persistent auxiliary-head parameters after $T_{\text{aux}}$ & $0$ & $0$ \\
    \bottomrule
  \end{tabular}
\end{table}

\subsection{Pretraining Regimes and Auxiliary-Head Details}

Across the three primary pretraining pairs in \cref{tab:downstream} (and the 60B Muon pair in \cref{app:derivations}):
\begin{enumerate}
  \item \textbf{60B Standard Regimes ($90{,}000$ steps, $283.1\text{B}$ tokens, $\mathrm{TPP} \approx 255$, global batch $384 \times 8{,}192$ tokens):} Trained with AdamW ($\beta_1 = 0.9$, $\beta_2 = 0.95$, weight decay $0.1$, $\epsilon = 10^{-8}$, $2{,}000$-step warmup, cosine decay). Endpoint validation losses at $90\text{k}$ steps are $1.7251$ for \texttt{Baseline}, $1.7016$ for $10\text{k}$ LLAL ($\Delta = -0.0235$), $1.7104$ for $10\text{k}$ \texttt{LLAL-AttnOnly} ($\Delta = -0.0148$), and $1.7003$ for $4\text{k}$ \texttt{Early-SWA-16} ($\Delta = -0.0249$). For the alternative-optimizer comparison at 60B (\cref{app:derivations}), we follow the scalable Muon recipe \cite{liu2025muon} (RMS-matched Newton--Schulz updates, QK-Clip, decoupled weight decay $0.1$) on hidden linear weights (FFNs, experts, and attention) and evaluate both router-optimizer choices: (i) Muon body with an AdamW router ($\Delta\mathcal{L}_{\text{val}} = -0.0206$ vs.\ AdamW \texttt{Baseline}) and (ii) Muon body with a Muon router ($\Delta\mathcal{L}_{\text{val}} = -0.0194$ vs.\ AdamW \texttt{Baseline}, reported in \cref{tab:app_muon_downstream} where $10\text{k}$ \texttt{Muon + LLAL} achieves $\Delta\mathcal{L}_{\text{val}} = -0.0251$ vs.\ \texttt{Muon Baseline} and $-0.0445$ vs.\ AdamW \texttt{Baseline}).
  \item \textbf{60B Overtrained Regime ($299{,}000$ steps, $1.881\text{T}$ tokens, $\mathrm{TPP} \approx 1{,}695$, $\epsilon = 10^{-12}$):} Trained with scaled global batch size ($768 \times 8{,}192$ tokens) and learning rate to probe heavy overtraining alongside $\epsilon = 10^{-12}$. \texttt{LLAL-2T} applies LLAL at $\mathrm{L1}$ over the first $T_{\text{aux}} = 4{,}000$ steps ($1.34\%$ of training, detached auxiliary $W_{\text{lm}}$; in a controlled $60\text{k}$-step 60B check, attached and detached $W_{\text{lm}}$ match within $0.0006$~nats). Endpoint validation loss decreases from $1.5736$ (\texttt{Baseline-2T}) to $1.5437$ (\texttt{LLAL-2T}, $\Delta = -0.0299$~nats).
  \item \textbf{180B WSD Regime ($135{,}000$ steps, $849.35\text{B}$ tokens, $\mathrm{TPP} \approx 272$):} \texttt{180B LLAL} applies LLAL at $\mathrm{L1}$ over the first $T_{\text{aux}} = 4{,}000$ steps (steps $0$--$3{,}999$, $2.96\%$ of training), lowering endpoint validation loss from $1.5575$ to $1.5358$ ($\Delta = -0.0217$~nats). Both 180B runs use a warmup--stable--decay schedule ($2{,}000$-step learning-rate warmup, constant plateau, cosine decay from step $117{,}000$) to confirm schedule-independence beyond cosine decay.
\end{enumerate}

\subsection{Evaluation Protocols and Paired Bootstrap Intervals}

\begin{figure}[!htbp]
  \centering
  \includegraphics[width=\textwidth]{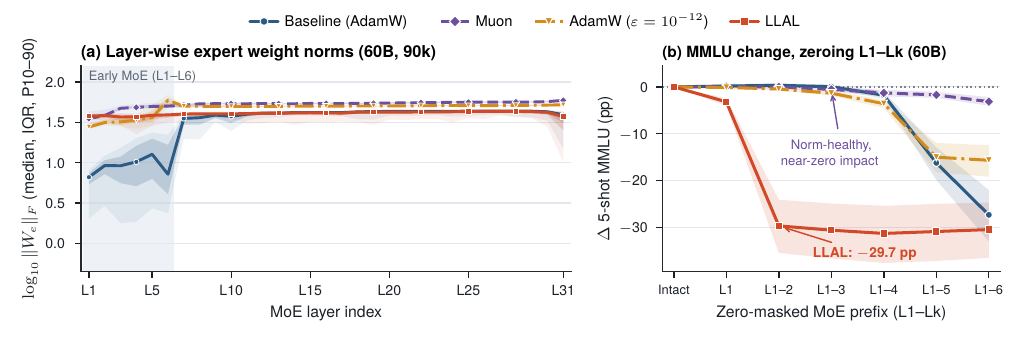}
  \caption{\textbf{Healthy expert weight norms do not imply functional utilization (60B, $283.1\text{B}$ tokens, $90\text{k}$ steps; $\mathrm{L0}$ is dense).} \textbf{(a)} Layer-wise routed-expert Frobenius weight norms ($\log_{10}\|W_e\|_F$; median, IQR, and P10--P90 bands across $768$ experts/layer, $\mathrm{L1}$--$\mathrm{L31}$). Standard AdamW ($\epsilon = 10^{-8}$) exhibits $\approx 10\times$ norm shrinkage in $\mathrm{L1}$--$\mathrm{L6}$, whereas Muon (Muon body + Muon router, $\epsilon_{\text{Muon}} = 10^{-7}$), small-$\epsilon$ AdamW ($\epsilon = 10^{-12}$ across all layers), and LLAL ($T_{\text{aux}} = 10\text{k}$) maintain healthy norms across all layers. \textbf{(b)} In-framework 5-shot $\Delta\text{MMLU}$ (percentage points vs.\ intact model, 95\% subject-cluster bootstrap bands) when zero-masking $\mathrm{L1}$--$\mathrm{L}k$ routed experts at inference: despite healthy norms, Muon and small-$\epsilon$ AdamW remain insensitive through $\mathrm{L1}$--$\mathrm{L3}$, whereas LLAL relies strongly on $\mathrm{L1}$--$\mathrm{L2}$ ($-29.71$~pp).}
  \label{fig:norm_illusion}
\end{figure}

We maintain a strict separation between our two evaluation pipelines so that intact benchmark comparisons and internal routed-branch lesions are always apples-to-apples:
\begin{itemize}
  \item \textbf{In-Framework Exact-Logit Evaluation (5-Shot MMLU and MMLU-Pro):} Evaluates exact 5-shot MMLU \cite{hendrycks2021mmlu} ($14{,}042$ questions across $57$ subjects) and 5-shot multiple-choice MMLU-Pro \cite{wang2024mmlupro} ($12{,}032$ questions across $14$ categories) directly inside Megatron-Core, enabling surgical forward-pass zero-masking of routed-expert outputs (\cref{fig:collapse}b, \cref{fig:norm_illusion}b, \cref{tab:app_optimizer_mask}) without checkpoint conversion. \cref{tab:app_harness_a} reports paired subject-cluster bootstrap 95\% confidence intervals across intact contrasts and cumulative prefix lesions. Note also that multi-layer prefix lesions are strongly super-additive: in \texttt{180B LLAL}, masking $\mathrm{L1}$ ($-1.25$~pp) or $\mathrm{L2}$ ($-0.98$~pp) individually is partially compensated by intact neighbors, whereas masking $\mathrm{L1}$--$\mathrm{L2}$ jointly drops MMLU by $-11.00$~pp.
  \item \textbf{Standardized 8-Benchmark \texttt{lm-eval} Suite:} Evaluates HuggingFace-converted checkpoints via SGLang \texttt{lm-eval} across eight benchmarks (\cref{tab:downstream,tab:mechanism,tab:app_muon_downstream}): MMLU \cite{hendrycks2021mmlu}, MMLU-Pro \cite{wang2024mmlupro}, GSM8K \cite{cobbe2021gsm8k}, MATH-500 \cite{hendrycks2021math}, BBH \cite{suzgun2023bbh}, HellaSwag \cite{zellers2019hellaswag}, 0-shot CommonsenseQA \cite{talmor2018commonsenseqa}, and greedy HumanEval \cite{chen2021humaneval} ($\text{pass@1}$ over $164$ problems). \cref{tab:app_harness_b} reports $20{,}000$-draw paired cluster/item bootstrap 95\% confidence intervals (resampling whole subtasks for MMLU [57], MMLU-Pro [14], and BBH [27], and paired items for GSM8K, MATH-500, and HellaSwag), quantifying benchmark-sampling variation conditional on fixed trained checkpoints.
\end{itemize}

\begin{table}[!htbp]
  \caption{\textbf{In-framework exact-logit 5-shot MMLU and MMLU-Pro paired subject-cluster bootstrap audit ($20{,}000$ draws, percentage-point differences [pp] with 95\% CIs, conditional on fixed checkpoints).} Summarizes intact model pairs and cumulative $\mathrm{L1}$--$\mathrm{L}k$ routed-expert prefix lesions at 60B ($90\text{k}$ steps; $280\text{k}$ denotes the final pre-conversion Megatron checkpoint audited in-framework on the $299\text{k}$ 60B-2T run) and 180B ($135\text{k}$ steps, $T_{\text{aux}} = 4\text{k}$).}
  \label{tab:app_harness_a}
  \vskip 0.08in
  \centering
  \footnotesize
  \begin{tabular}{@{}llcc@{}}
    \toprule
    Cohort & Model or Prefix-Lesion Contrast & $\Delta$MMLU (pp) & $\Delta$MMLU-Pro (pp) \\
    \midrule
    \multirow{6}{*}{60B Intact}
      & $10\text{k}$ LLAL $-$ Baseline ($90\text{k}$) & $+3.93\;[+3.01, +5.02]$ & $+4.07\;[+2.83, +5.55]$ \\
      & $40\text{k}$ LLAL $-$ Baseline ($90\text{k}$) & $+0.52\;[-0.35, +1.53]$ & $+2.20\;[+1.01, +3.55]$ \\
      & $10\text{k}$ LLAL $-$ $40\text{k}$ LLAL ($90\text{k}$) & $+3.41\;[+2.37, +4.52]$ & $+1.87\;[+0.97, +2.74]$ \\
      & Muon $+$ LLAL $-$ Muon, AdamW rtr ($90\text{k}$) & $+1.42\;[+0.47, +2.45]$ & $+0.66\;[-0.55, +1.73]$ \\
      & Muon $+$ LLAL $-$ Muon, Muon rtr ($90\text{k}$) & $+1.37\;[+0.69, +2.03]$ & $+0.46\;[-0.12, +1.14]$ \\
      & $4\text{k}$ LLAL-2T $-$ Baseline-2T ($280\text{k}$) & $+3.33\;[+2.44, +4.22]$ & $+5.96\;[+4.68, +7.62]$ \\
    \midrule
    \multirow{6}{*}{60B Mask $-$ Intact}
      & AdamW Baseline ($\mathrm{L1}$--$\mathrm{L2}$, $90\text{k}$) & $+0.33\;[-0.01, +0.75]$ & $-0.16$ \\
      & AdamW Baseline ($\mathrm{L1}$--$\mathrm{L3}$, $90\text{k}$) & $+0.04\;[-0.47, +0.52]$ & $-0.38\;[-0.62, -0.13]$ \\
      & AdamW Baseline ($\mathrm{L1}$--$\mathrm{L5}$, $90\text{k}$) & $-16.24\;[-19.90, -12.93]$ & $-5.09\;[-6.98, -3.53]$ \\
      & AdamW $10\text{k}$ LLAL ($\mathrm{L1}$--$\mathrm{L2}$, $90\text{k}$) & $-29.71\;[-35.47, -24.12]$ & $-12.01$ \\
      & Muon, Muon rtr ($\mathrm{L1}$--$\mathrm{L2}$, $90\text{k}$) & $-0.01$ & $-0.07$ \\
      & AdamW $\epsilon = 10^{-12}$ ($\mathrm{L1}$--$\mathrm{L2}$, $90\text{k}$) & $-0.46$ & $-0.22$ \\
    \midrule
    \multirow{5}{*}{180B ($135\text{k}$)}
      & Intact: $4\text{k}$ LLAL $-$ Baseline & $+2.84\;[+2.00, +3.77]$ & $+4.75\;[+3.47, +6.16]$ \\
      & Baseline Mask ($\mathrm{L1}$--$\mathrm{L2}$) $-$ Intact & $-0.26\;[-0.52, \phantom{+}0.00]$ & $+0.02\;[-0.24, +0.33]$ \\
      & Baseline Mask ($\mathrm{L1}$--$\mathrm{L5}$) $-$ Intact & $-0.56\;[-0.99, -0.10]$ & $-0.70$ \\
      & $4\text{k}$ LLAL Mask ($\mathrm{L1}$--$\mathrm{L2}$) $-$ Intact & $-11.00\;[-12.98, -8.95]$ & $-11.11\;[-12.92, -9.53]$ \\
      & $4\text{k}$ LLAL Mask ($\mathrm{L1}$--$\mathrm{L5}$) $-$ Intact & $-38.73\;[-45.41, -32.18]$ & --- \\
    \bottomrule
  \end{tabular}
\end{table}

\begin{table}[!htbp]
  \caption{\textbf{Standardized \texttt{lm-eval} paired subtask/item bootstrap differences (LLAL minus matched \texttt{Baseline}, percentage points [pp], $\uparrow$, with 95\% CIs across $20{,}000$ draws).} Reported across the six core benchmarks with archived item-level bootstrap records (within $0.01$~pp of differences between 2-decimal rounded entries in \cref{tab:downstream,tab:app_muon_downstream}).}
  \label{tab:app_harness_b}
  \vskip 0.08in
  \centering
  \resizebox{\textwidth}{!}{%
  \begin{tabular}{@{}lcccccc@{}}
    \toprule
    Model Pair (\texttt{LLAL} $T_{\text{aux}}$ vs.\ \texttt{Baseline}) & $\Delta$MMLU & $\Delta$MMLU-Pro & $\Delta$GSM8K & $\Delta$MATH-500 & $\Delta$BBH & $\Delta$HellaSwag \\
    \midrule
    60B AdamW ($T_{\text{aux}}{=}10\text{k}$, $283\text{B}$ tok, $90\text{k}$) & $+3.82\;[+2.90, +4.90]$ & $+2.26\;[+1.19, +3.51]$ & $+3.56\;[+0.83, +6.37]$ & $+0.60\;[-2.80, +4.00]$ & $+2.09\;[+0.17, +3.94]$ & $+1.28\;[+0.81, +1.76]$ \\
    60B Muon ($T_{\text{aux}}{=}10\text{k}$, $283\text{B}$ tok, $90\text{k}$) & $+1.49\;[+0.75, +2.22]$ & $+0.67\;[-0.45, +1.90]$ & $+3.94\;[+1.21, +6.67]$ & $+3.00\;[-0.20, +6.20]$ & $+1.67\;[-0.30, +4.02]$ & $+1.20\;[+0.72, +1.68]$ \\
    60B Overtrained ($T_{\text{aux}}{=}4\text{k}$, $1.88\text{T}$ tok, $299\text{k}$) & $+3.63\;[+2.85, +4.52]$ & $+5.32\;[+3.89, +6.90]$ & $+3.71\;[+0.91, +6.60]$ & $+2.80\;[-1.00, +6.60]$ & $+2.04\;[-0.35, +4.43]$ & $+1.05\;[+0.59, +1.50]$ \\
    180B WSD ($T_{\text{aux}}{=}4\text{k}$, $849\text{B}$ tok, $135\text{k}$) & $+3.09\;[+2.23, +3.94]$ & $+1.68\;[+0.84, +2.78]$ & $+6.82\;[+4.02, +9.63]$ & $\phantom{+}0.00\;[-4.00, +4.00]$ & $+0.08\;[-2.19, +2.50]$ & $+1.36\;[+0.92, +1.82]$ \\
    \bottomrule
  \end{tabular}%
  }
\end{table}

\section{Optimizer $\epsilon$-Capping Derivations and the Weight-Norm Illusion}
\label{app:derivations}

\subsection{AdamW Decoupled Weight-Decay Equilibrium Under $\epsilon$-Damping}

Consider a parameter tensor $W \in \mathbb{R}^{m \times n}$ updated by AdamW \cite{loshchilov2019decoupled} with learning rate $\eta$, decoupled weight decay $\lambda_{\text{wd}}$, bias-corrected moments $(\hat{m}_t, \hat{v}_t)$, and numerical floor $\epsilon$:
\begin{equation}
  W_{t+1} = (1 - \eta \lambda_{\text{wd}}) W_t - \eta \, U_t,
  \qquad
  U_t = \frac{\hat{m}_t}{\sqrt{\hat{v}_t} + \epsilon}.
\end{equation}
Under approximate local stationarity where the stochastic update step $U_t$ is nearly orthogonal in expectation to $W_t$ ($\mathbb{E}[\langle W_t, U_t \rangle] \approx 0$ \cite{kosson2024rotational,wang2024adamw}) and $\eta\lambda_{\text{wd}} \ll 1$, taking expected squared Frobenius norms yields $2 \eta \lambda_{\text{wd}} \mathbb{E}\|W\|_F^2 \approx \eta^2 \mathbb{E}\|U\|_F^2$, or
\begin{equation}
  \mathrm{RMS}(W) \approx \sqrt{\frac{\eta}{2\lambda_{\text{wd}}}} \, \mathrm{RMS}\!\left(\frac{\hat{m}}{\sqrt{\hat{v}} + \epsilon}\right)
  = \sqrt{\frac{\eta}{2\lambda_{\text{wd}}}} \, \underbrace{\mathrm{RMS}\!\left(\frac{\hat{m}}{\sqrt{\hat{v}}}\right)}_{\text{undamped SNR}} \cdot \underbrace{\frac{\mathrm{RMS}(\hat{m} / (\sqrt{\hat{v}} + \epsilon))}{\mathrm{RMS}(\hat{m} / \sqrt{\hat{v}})}}_{\epsilon\text{-damping factor } \rho_\epsilon}.
  \label{eq:app_adamw_eq}
\end{equation}
For zero-mean i.i.d.\ gradients with concentrated $\hat{v}$, $\mathrm{RMS}(\hat{m}/\sqrt{\hat{v}}) \approx \sqrt{(1 - \beta_1)/(1 + \beta_1)} \approx 0.229$ at $\beta_1 = 0.9$. Saved 60B AdamW optimizer states confirm that even in collapsed shallow layers ($\mathrm{L1}$--$\mathrm{L6}$), routed experts maintain undamped $\mathrm{RMS}(\hat{m}/\sqrt{\hat{v}}) \in [0.215, 0.228]$, identical to healthy middle layers (\cref{fig:collapse}c). However, once shallow backpropagated gradients plunge so that $\sqrt{\hat{v}} \ll \epsilon = 10^{-8}$ (e.g., median $\mathrm{L1}$ down-projection $\sqrt{\hat{v}}$ drops $39\times$ from $4.12 \times 10^{-8}$ at step $2\text{k}$ to $1.06 \times 10^{-9}$ at step $10\text{k}$), $\rho_\epsilon \ll 1$ throttles the adaptive update while decoupled weight decay continues shrinking $W$, yielding cross-expert Pearson correlations between $\|W_e\|_F$ and $\rho_\epsilon$ of $r = 0.994$ in $\mathrm{L3}$--$\mathrm{L5}$ and $r = 0.941$ in $\mathrm{L1}$ at step $90{,}000$.

\subsection{Shared-versus-Routed Second-Moment Scaling}

We next compare the second-moment scale of the always-active shared expert in $\mathrm{L1}$--$\mathrm{L6}$ against sparsely dispatched routed experts in the same layer. Let $B$ denote batch tokens, $q = K/E = 8/768 \approx 0.0104$ the routed selection probability under balanced dispatch, and $a \approx \beta / K = 2.5 / 8 = 0.3125$ the typical normalized gating weight in \cref{eq:moe}. Decomposing per-token local parameter gradients as $x_t = \mu + \xi_t$ ($\mathbb{E}[\xi_t] = 0$, $\operatorname{Var}(\xi_t) = \sigma^2$) and comparing the shared expert $g_{\text{sh}} = \frac{1}{B}\sum_{t=1}^B x_t$ against a routed expert $g_r = \frac{1}{B}\sum_{t=1}^B \mathbb{I}_t a x_t$ ($\Pr(\mathbb{I}_t = 1) = q$) gives
\begin{equation}
  R \equiv \frac{\sqrt{v_{\text{sh}}}}{\sqrt{v_r}} \approx \sqrt{\frac{\mu^2 + \sigma^2 / B}{a^2 q^2 \mu^2 + a^2 q \sigma^2 / B}},
\end{equation}
bracketing the scale gap between two idealized limits:
\begin{itemize}
  \item \textbf{Noise-dominated limit ($\mu^2 \ll \sigma^2 / B$):} $R_{\text{noise}} \approx \frac{1}{a\sqrt{q}} = \frac{\sqrt{KE}}{\beta} = \frac{\sqrt{8 \times 768}}{2.5} \approx 31.4$.
  \item \textbf{Mean-dominated limit ($\mu^2 \gg \sigma^2 / B$):} $R_{\text{signal}} \approx \frac{1}{aq} = \frac{E}{\beta} = \frac{768}{2.5} \approx 307.2$.
\end{itemize}
Empirically, $\sqrt{\hat{v}_{\text{sh}}} / \sqrt{\hat{v}_r}$ lies in $30$--$100\times$ across layers (\cref{fig:collapse}c): when $\sqrt{\hat{v}_{\text{sh}}}$ falls to $\sim 10^{-8}$ in $\mathrm{L1}$--$\mathrm{L6}$, routed experts fall into $10^{-10}$--$3 \times 10^{-10} \ll \epsilon_{\text{AdamW}}$.

\subsection{Effective $\epsilon$ Calibration Between Muon and AdamW and Prefix Lesions}

In Muon \cite{jordan2024muon,liu2025muon}, an expert momentum matrix $M \in \mathbb{R}^{A \times B}$ ($1536 \times 512$ in 60B routed experts) is normalized globally via $X_0 = M / \max(\|M\|_F, \epsilon_{\text{Muon}})$ with $\epsilon_{\text{Muon}} = 10^{-7}$ before $k = 5$ quintic Newton--Schulz steps ($a = 3.4445$). Distributing energy across $r = \min(A, B) = 512$ singular directions gives typical singular value $\sigma_{\text{typ}} \approx \sqrt{AB/r}\,\mathrm{RMS}(M) = \sqrt{1536}\,\mathrm{RMS}(M) \approx 39.2\,\mathrm{RMS}(M)$, and five Newton--Schulz iterations amplify small singular values by $a^5 \approx 484\times$. Consequently, $x_5$ drops below $0.5$ only when $\mathrm{RMS}(M) \sim \frac{0.5 \times 10^{-7}}{484 \times 39.2} \approx 2.6 \times 10^{-12}$; accounting for EMA momentum smoothing ($\mathrm{RMS}(M) \approx \sqrt{(1-\beta)/(1+\beta)}\,\mathrm{RMS}(g) \approx 0.16\,\mathrm{RMS}(g)$ at $\beta = 0.95$) maps $\epsilon_{\text{Muon}} = 10^{-7}$ to an elementwise AdamW intervention scale of $\epsilon_{\text{AdamW}} \sim 1.6 \times 10^{-11}$ (unrelated to RMS-matching, which scales attenuated and unattenuated steps equally).

Setting $\epsilon_{\text{AdamW}} = 10^{-12}$ on the first six or all MoE layers indeed prevents norm shrinkage just like Muon (\cref{fig:norm_illusion}a) without improving validation loss ($+0.0063$ and $+0.0013$~nats; \cref{fig:app_valloss}d). However, \cref{tab:app_optimizer_mask} and \cref{fig:norm_illusion}b show that under both Muon and $\epsilon = 10^{-12}$ AdamW, shallow momentum continues decaying ($290\times$ in Muon $\mathrm{L1}$ across steps $500$--$40\text{k}$) and zero-masking $\mathrm{L1}$--$\mathrm{L3}$ routed experts barely alters MMLU or MMLU-Pro (dropping only $-1.72$~pp even across $\mathrm{L1}$--$\mathrm{L5}$ in Muon vs.\ $-32.13$~pp when $10\text{k}$ LLAL is added)---confirming that preserving parameter norms does not by itself rescue functional utilization. Adding $10\text{k}$-step LLAL on top of 60B Muon lowers validation loss by $-0.0251$~nats ($-0.0445$ vs.\ AdamW \texttt{Baseline}), restores strong early-layer causal reliance (\cref{tab:app_optimizer_mask}), and lifts the 8-benchmark \texttt{lm-eval} mean from $41.20\%$ to $42.42\%$ (\cref{tab:app_muon_downstream}).

\begin{table}[!htbp]
  \caption{\textbf{60B Muon standardized 8-benchmark \texttt{lm-eval} evaluation with and without $10\text{k}$-step LLAL ($\%$, $\uparrow$; $283.1\text{B}$ tokens, $90\text{k}$ steps).} Both runs use a Muon body and Muon router; $\Delta\mathcal{L}_{\text{val}}$ (nats/token, $\downarrow$) is relative to \texttt{Muon Baseline} ($-0.0445$~nats relative to 60B AdamW \texttt{Baseline}).}
  \label{tab:app_muon_downstream}
  \vskip 0.08in
  \centering
  \resizebox{\textwidth}{!}{%
  \begin{tabular}{@{}lrrrrrrrrrr@{}}
    \toprule
    60B Muon Variant ($T_{\text{aux}}$) & $\Delta\mathcal{L}_{\text{val}}\,(\downarrow)$ & MMLU & MMLU-Pro & GSM8K & MATH-500 & BBH & HellaSwag & CSQA & HumanEval & 8-Task Avg ($\uparrow$) \\
    \midrule
    \texttt{Muon Baseline} & $0.0000$ & $54.94$ & $25.43$ & $38.29$ & $19.00$ & $36.02$ & $76.25$ & $\mathbf{55.86}$ & $\mathbf{23.78}$ & $41.20$ \\
    \textbf{\texttt{Muon + LLAL}} ($10\text{k}$) & $\mathbf{-0.0251}$ & $\mathbf{56.42}$ & $\mathbf{26.11}$ & $\mathbf{42.23}$ & $\mathbf{22.00}$ & $\mathbf{37.69}$ & $\mathbf{77.45}$ & $54.87$ & $22.56$ & $\mathbf{42.42}$ \\
    \bottomrule
  \end{tabular}%
  }
\end{table}

\begin{table}[!htbp]
  \caption{\textbf{60B in-framework 5-shot \texttt{MMLU / MMLU-Pro} accuracy ($\%$, $\uparrow$) under cumulative routed-expert prefix masking across optimizers and $\epsilon$ floors ($283.1\text{B}$ tokens, step $90{,}000$).} Each cell reports \texttt{MMLU / MMLU-Pro}. Both Muon variants and both $\epsilon = 10^{-12}$ AdamW variants retain healthy norms (\cref{fig:norm_illusion}a) yet exhibit near-zero reliance on $\mathrm{L1}$--$\mathrm{L3}$ without \texttt{LLAL}, whereas adding $10\text{k}$ \texttt{LLAL} makes early layers causally essential under both AdamW ($-29.71$~pp MMLU on $\mathrm{L1}$--$\mathrm{L2}$) and Muon ($-32.13$~pp MMLU on $\mathrm{L1}$--$\mathrm{L5}$).}
  \label{tab:app_optimizer_mask}
  \vskip 0.08in
  \centering
  \resizebox{\textwidth}{!}{%
  \begin{tabular}{@{}lccccccc@{}}
    \toprule
    Zero-Masked Prefix & AdamW Base & Muon (AdamW rtr) & Muon (Muon rtr) & AdamW $\epsilon{=}10^{-12}$ ($\mathrm{L1}$--$\mathrm{L6}$) & AdamW $\epsilon{=}10^{-12}$ (all) & \textbf{AdamW + LLAL} ($10\text{k}$) & \textbf{Muon + LLAL} ($10\text{k}$) \\
    \midrule
    Intact ($0$ masked) & $51.62 / 18.99$ & $53.72 / 20.89$ & $54.85 / 23.31$ & $54.07 / 19.62$ & $54.02 / 20.21$ & $\mathbf{55.55 / 23.06}$ & $\mathbf{56.22 / 23.77}$ \\
    Mask $\mathrm{L1}$ & $51.79 / 19.10$ & $53.77 / 20.88$ & $54.89 / 23.64$ & $53.97 / 19.23$ & $53.90 / 20.23$ & $52.35 / 20.35$ & $55.19 / 23.55$ \\
    Mask $\mathrm{L1}$--$\mathrm{L2}$ & $51.95 / 18.83$ & $53.53 / 20.61$ & $54.84 / 23.25$ & $54.00 / 19.25$ & $53.56 / 19.99$ & $\mathbf{25.84 / 11.05}$ & $49.00 / 19.40$ \\
    Mask $\mathrm{L1}$--$\mathrm{L3}$ & $51.65 / 18.61$ & $53.38 / 20.94$ & $54.31 / 22.69$ & $53.67 / 19.20$ & $52.67 / 19.32$ & $24.92 / 11.62$ & $36.18 / 13.75$ \\
    Mask $\mathrm{L1}$--$\mathrm{L4}$ & $49.83 / 17.94$ & $52.71 / 20.61$ & $53.55 / 22.22$ & $53.38 / 19.02$ & $50.42 / 18.88$ & $24.22 / 11.34$ & $25.32 / 10.61$ \\
    Mask $\mathrm{L1}$--$\mathrm{L5}$ & $35.37 / 13.90$ & $51.41 / 20.15$ & $53.13 / 22.22$ & $50.75 / 18.78$ & $38.99 / 14.74$ & $24.63 / 10.99$ & $\mathbf{24.10 / 11.48}$ \\
    Mask $\mathrm{L1}$--$\mathrm{L6}$ & $24.26 / 11.18$ & $51.03 / 19.61$ & $51.69 / 21.54$ & $47.09 / 17.06$ & $38.33 / 14.19$ & $25.05 / 10.97$ & $23.17 / 11.45$ \\
    \bottomrule
  \end{tabular}%
  }
\end{table}

\section{Intra-MoE Routing and Load-Balancing Controls}
\label{app:controls}

\cref{tab:app_controls} summarizes targeted pretraining controls on 5B (32 layers, top-$8/512$ routed experts plus $1$ shared expert) and 60B (32 layers, top-$8/768$ routed experts plus $1$ shared expert) testing whether intra-MoE balancing, router stability, data/batch scaling, or framework gradient-buffer semantics account for silent expert death:
\begin{itemize}
  \item \textbf{Shared-expert competition ($\beta$ sweep on 5B MoE):} Sweeping the routed scaling factor $\beta \in \{2.5, 8.0, 16.0\}$ in \cref{eq:moe} shows that shared-expert dominance is not the root cause: $\beta = 16$ prevents collapse in $\mathrm{L1}$ only by shifting severe collapse onto $\mathrm{L2}$ (a cross-layer seesaw effect across the shared residual stream).
  \item \textbf{Early load balancing and bias-update dynamics:} Enforcing tight early balance via full-batch Quantile-Balancing \cite{su2026qb} (5B and 60B) or $5\times$ faster bias steps ($\gamma = 0.005$), or damping router-bias oscillation via $100\times$ smaller $\gamma = 10^{-5}$, overload-matched proportional soft updates ($c_i = \alpha u_i - o_i$ with $\alpha = \sum_j o_j / \sum_j u_j$), or bias momentum, leaves shallow expert collapse unchanged.
  \item \textbf{Router churn and router learning rate:} Measuring top-$8$ expert retention $|\operatorname{Top8}_t \cap \operatorname{Top8}_{t+k}| / 8$ on identical inputs across pretraining checkpoints reveals a pronounced stability trough in $\mathrm{L1}$--$\mathrm{L6}$ across steps $1\text{k}$--$2\text{k}$ ($\mathrm{L6}$ dipping to $6.2\%$). Scaling the router learning rate by $\approx 0.1\times$ ($0.125\times$ in config) on 60B partially improves $\mathrm{L3}$--$\mathrm{L6}$ norms and in-framework 5-shot MMLU ($51.62\% \to 53.99\%$) but worsens $\mathrm{L1}$ collapse and raises validation loss by $+0.0095$~nats.
  \item \textbf{Unselected-expert gradient buffers, batch size, and data mix:} Skipping weight decay and AdamW state updates on zero-token experts (\texttt{grad=None} vs.\ Megatron's zero-filled buffer \texttt{grad=0}) on the smaller-batch 5B model changes validation loss by $-0.0007$~nats without rescuing early layers. Increasing global batch size by $2.7\times$ ($>700\text{B}$ tokens on 60B) barely alters shallow collapse, while lower-quality web-heavy data accelerates $\mathrm{L1}$ collapse without changing its qualitative structure.
\end{itemize}

\begin{table}[!htbp]
  \caption{\textbf{Summary of intra-MoE routing, load-balancing, and batch/data controls on 5B (top-$8/512$) and 60B (top-$8/768$) sparse MoEs.} None of these intra-MoE adjustments resolves lower-layer functional collapse without \texttt{LLAL} or early attention localization.}
  \label{tab:app_controls}
  \vskip 0.08in
  \centering
  \small
  \begin{tabular}{@{}>{\raggedright\arraybackslash}p{3.4cm}>{\raggedright\arraybackslash}p{5.2cm}>{\raggedright\arraybackslash}p{7.2cm}@{}}
    \toprule
    Control Category & Tested Modification (Model Scale) & Observed Outcome \\
    \midrule
    Routed scale $\beta$ & $\beta \in \{2.5, 8, 16\}$ (5B, top-$8/512$, $50\text{k}$ steps) & $\beta{=}16$ prevents collapse in $\mathrm{L1}$ only by shifting severe collapse onto $\mathrm{L2}$ (cross-layer seesaw). \\
    Strong early load balance & Quantile-Balancing \cite{su2026qb} (5B, 60B); $5\times \gamma$ bias step ($0.005$, 60B) & Flattens early $\operatorname{MaxVio}$ ($+0.0031$~nats at 5B $50\text{k}$), but $\mathrm{L1}$--$\mathrm{L5}$ norms still collapse. \\
    Smooth / slow bias updates & $\gamma = 10^{-5}$; overload-matched soft step; bias momentum (60B, $90\text{k}$) & $\gamma = 10^{-5}$ worsens retention; soft and momentum updates leave validation loss and shallow collapse unchanged. \\
    Reduced router LR & $0.1\times$ ($0.125\times$) router LR (60B, $90\text{k}$ steps) & Improves $\mathrm{L3}$--$\mathrm{L6}$ norms, but worsens $\mathrm{L1}$ collapse and raises validation loss ($+0.0095$~nats). \\
    Unselected-expert skip & \texttt{grad=None} vs.\ \texttt{grad=0} on 0-token experts (5B, $50\text{k}$) & $\Delta\mathcal{L}_{\text{val}} = -0.00072$~nats; early-layer norm collapse unchanged. \\
    Batch size \& data quality & $2.7\times$ batch size ($700\text{B}+$ tok); web-heavy mix (60B) & $2.7\times$ batch size leaves $\mathrm{L1}$--$\mathrm{L5}$ similar; lower-quality data accelerates $\mathrm{L1}$ collapse. \\
    \bottomrule
  \end{tabular}
\end{table}

\section{Extended Per-Head Attention Telemetry and Validation-Loss Trajectories}
\label{app:attention}

\begin{figure}[!htbp]
  \centering
  \includegraphics[width=\textwidth]{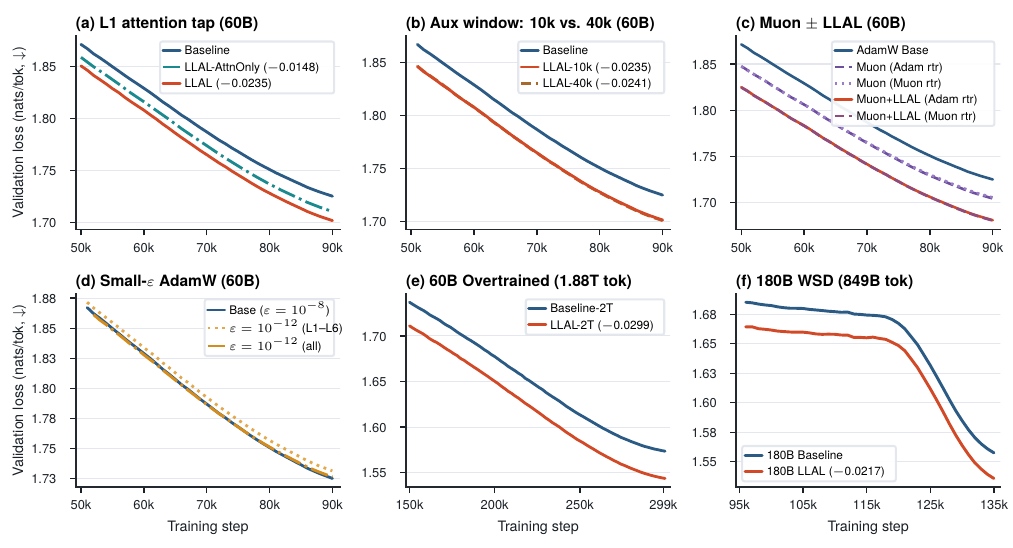}
  \caption{\textbf{Validation-loss trajectories (nats/token, $\downarrow$) across 60B, 60B-2T, and 180B pretraining cohorts.} \textbf{(a)} 60B $\mathrm{L1}$ attention-only tap (\texttt{LLAL-AttnOnly}, $\Delta = -0.0148$~nats) vs.\ block-output LLAL ($\Delta = -0.0235$~nats, $90\text{k}$ steps). \textbf{(b)} 60B auxiliary window duration: $T_{\text{aux}} = 10\text{k}$ ($\Delta = -0.0235$) vs.\ $40\text{k}$ ($\Delta = -0.0241$; $10\text{k}$ outperforms $40\text{k}$ by $+3.41$~pp MMLU). \textbf{(c)} 60B Muon $\pm$ $10\text{k}$ LLAL across AdamW-router (\texttt{Adam rtr}) and Muon-router (\texttt{Muon rtr}) configurations (both \texttt{Muon+LLAL} curves overlap closely at $\approx -0.0445$~nats vs.\ \texttt{AdamW Base}). \textbf{(d)} 60B small-$\epsilon$ AdamW ($\epsilon = 10^{-12}$ on $\mathrm{L1}$--$\mathrm{L6}$ or all layers: preserves norms without lowering loss). \textbf{(e)} 60B Overtrained ($1.88\text{T}$ tokens, steps $150\text{k}$--$299\text{k}$): $4\text{k}$ \texttt{LLAL-2T} lowers endpoint loss by $-0.0299$~nats. \textbf{(f)} 180B WSD ($849\text{B}$ tokens, steps $95\text{k}$--$135\text{k}$): $4\text{k}$ \texttt{180B LLAL} lowers endpoint loss by $-0.0217$~nats.}
  \label{fig:app_valloss}
\end{figure}

\begin{figure}[!htbp]
  \centering
  \includegraphics[width=\textwidth]{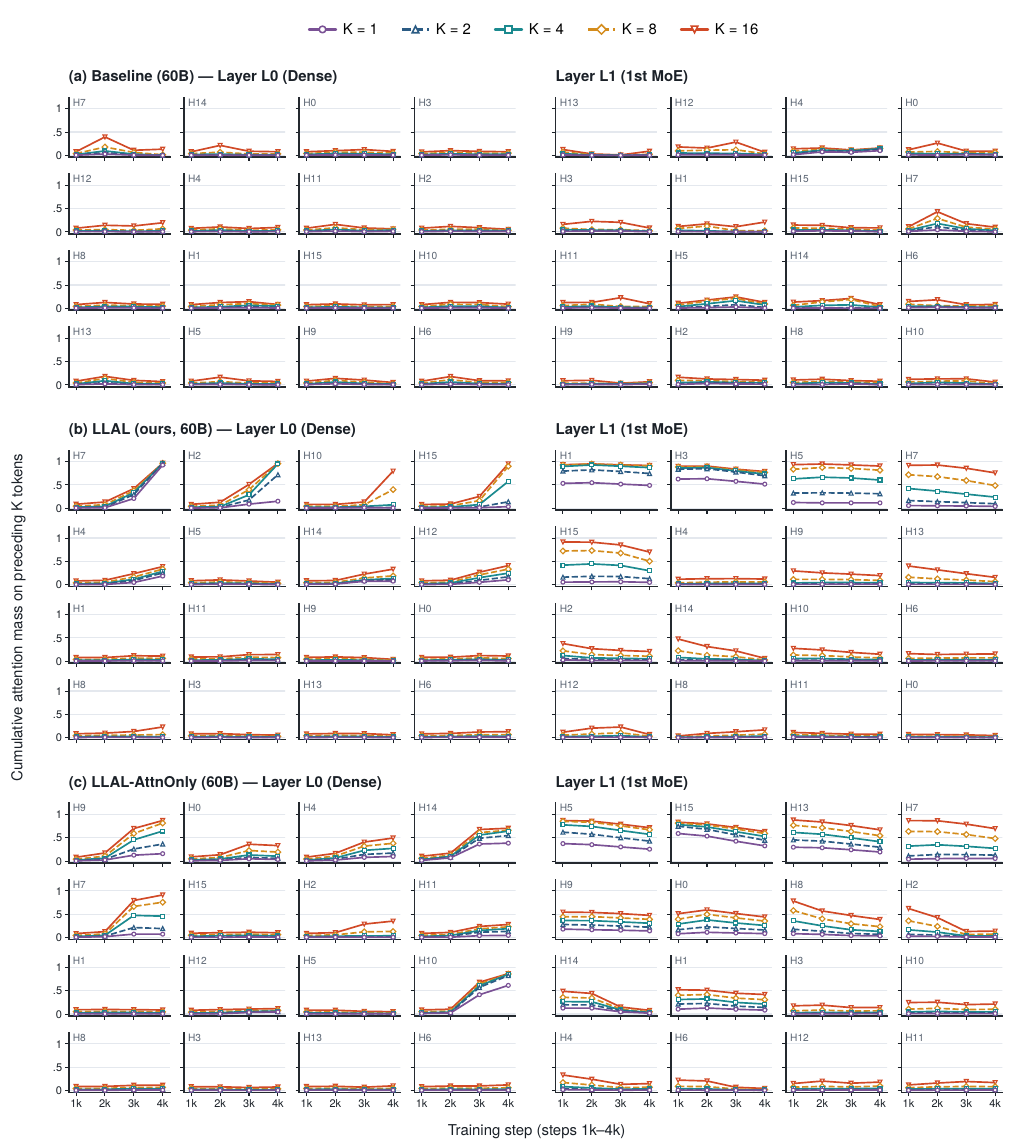}
  \caption{\textbf{Early per-head local attention formation across dense $\mathrm{L0}$ and first-MoE $\mathrm{L1}$ on 60B ($8\text{K}$ context, steps $1{,}000$--$4{,}000$).} Cumulative attention probability mass on the $K \in \{1, 2, 4, 8, 16\}$ strictly preceding tokens across all 16 MLA heads for \textbf{(a)} \texttt{Baseline}, \textbf{(b)} LLAL ($T_{\text{aux}} = 10\text{k}$), and \textbf{(c)} \texttt{LLAL-AttnOnly} ($T_{\text{aux}} = 10\text{k}$, $0$ MoE aux gradient), ordered per panel from lowest to highest step-$2\text{k}$ attention entropy and labeled by physical head index ($\mathrm{H0}$--$\mathrm{H15}$).}
  \label{fig:app_attn_heads}
\end{figure}

\cref{fig:app_valloss} compares validation-loss trajectories across our 60B, 60B-2T, and 180B experimental cohorts, and \cref{fig:app_attn_heads} displays per-head cumulative preceding-$K$-token attention probability mass ($K \in \{1, 2, 4, 8, 16\}$, $1 \le q - k \le K$, evaluated over $12$ packed $8{,}192$-token sequences on 60B) across all 16 MLA heads of dense $\mathrm{L0}$ and first-MoE $\mathrm{L1}$ over steps $1{,}000$--$4{,}000$. Under \texttt{Baseline}, mild local concentration near step $2{,}000$ disperses by step $4{,}000$ with $0/16$ heads reaching $0.5$ on $K = 16$. Under LLAL and \texttt{LLAL-AttnOnly}, $5/16$ $\mathrm{L1}$ heads (led by physical heads $\mathrm{H1}, \mathrm{H3}, \mathrm{H5}, \mathrm{H7}$ exceeding $0.90$) and $9/16$ $\mathrm{L1}$ heads ($\mathrm{H5}, \mathrm{H15}, \mathrm{H13}, \mathrm{H7}$) concentrate $\ge 0.5$ mass on $K = 16$ by step $1{,}000$---while preserving the remaining heads for broader non-local context---followed by $\mathrm{L0}$ head localization at steps $3{,}000$--$4{,}000$.

\section{Five-Scale Pretraining Ladder ($\mathrm{TPP} = 500$), Load Balance, and CKA Protocol}
\label{app:scaling}

\subsection{Ladder Configurations, Token-to-Parameter Ratio (TPP), FLOP Accounting, and Fit Sensitivity}

\cref{tab:app_ladder} details the five-scale sparse MoE pretraining ladder ($\mathrm{ld1}$--$\mathrm{ld5}$). Every scale uses one initial dense block ($\mathrm{L0}$, intermediate width $3 d_{\text{model}}$) followed by $L_b - 1$ top-$8/768$ MoE blocks (per-expert width $d_{\text{ff}} = d_{\text{model}}/4$, one shared expert, sequence-level load-balance regularizer $10^{-4}$), context length $S = 8{,}192$, vocabulary $V = 257{,}792$, and $T_{\text{aux}} = 2{,}000$ LLAL steps ($\lambda_0 = 0.1$, linear decay). All five scales are trained at a fixed active token-to-parameter ratio of $\mathbf{\mathrm{TPP} \approx 500}$~\textbf{tokens per active non-embedding matrix parameter} ($500.1$--$500.5$ across $\mathrm{ld1}$--$\mathrm{ld5}$, corresponding to $10.0$--$11.9$ tokens per stored non-embedding matrix parameter) and evaluated on three held-out corpora: primary Held-out Validation ($1.00\text{B}$ tokens, $122{,}112$ packed $8\text{K}$ sequences), a 5-domain web/QA/math/code/SFT validation mix ($152$ sequences), and post-cutoff July-2026 contamination-free text ($1{,}472$ sequences). Analytical training compute follows standard dense/active matrix-FLOP accounting: $C_{\text{base}} = F_{\text{token}} \cdot \text{steps} \cdot \text{GBS} \cdot S$ with $F_{\text{token}} = 3[2 N_{\text{act}} + 2 d_{\text{model}} V + 2 L_b H (d_{qk} + d_{\text{rope}} + d_v) S / 2]$ (where MLA head dimensions are $d_{qk} + d_{\text{rope}} + d_v = 128 + 64 + 128$), and $C_{\text{LLAL}} = C_{\text{base}} + 6 d_{\text{model}} V \cdot T_{\text{aux}} \cdot \text{GBS} \cdot S$ for an attached auxiliary head ($4 d_{\text{model}} V$ when $W_{\text{lm}}$ is detached; $1\text{ PFLOP/s-day} = 8.64 \times 10^{19}\text{ FLOPs}$). Base compute budgets span $2.311$ to $58.170$~PFLOP/s-days, with attached-head LLAL FLOP overheads of $+1.872\%$, $+1.005\%$, $+0.621\%$, $+0.527\%$, and $+0.397\%$ across $\mathrm{ld1}$--$\mathrm{ld5}$. On primary Held-out Validation, inverting the OLS power-law fit $L(C) = A C^{-\alpha}$ at the largest baseline's fitted loss ($1.7145$~nats) yields $58.170 / 48.482 = 1.1998\times$ ($1.1974\times$ at the largest LLAL fitted loss); fitting an irreducible-offset power law $L(C) = E + A C^{-\alpha}$ (Huber loss) yields $1.2150\times$, all five leave-one-scale-out power-law refits fall within $1.1818\times$--$1.2135\times$, and 3-scale refits on $\mathrm{ld1}$--$\mathrm{ld3}$ yield $1.2131\times$ on seed~2026 vs.\ $1.2175\times$ on seed~1234. On large-scale runs (\cref{tab:app_model_sizes}), identical accounting yields $+2.021\%$ attached ($+1.348\%$ detached) at 60B ($10\text{k}/90\text{k}$), $+0.243\%$ attached ($+0.162\%$ detached) at 60B-2T ($4\text{k}/299\text{k}$), and $+0.358\%$ attached ($+0.239\%$ detached) at 180B ($4\text{k}/135\text{k}$).

\begin{table}[!htbp]
  \caption{\textbf{Five-scale sparse MoE pretraining ladder ($\mathrm{ld1}$--$\mathrm{ld5}$, top-$8/768$, fixed $\mathrm{TPP} \approx 500$ tokens/active matrix parameter, $T_{\text{aux}} = 2{,}000$, seed~1234): architectures, steps, compute budgets, TPP, and endpoint validation losses (nats/token, $\downarrow$).} Unrounded Held-out Validation losses decrease by $-0.0347, -0.0399, -0.0230, -0.0265$, and $-0.0237$~nats across $\mathrm{ld1}$--$\mathrm{ld5}$ ($-0.0402$ to $-0.0162$ on the 5-domain mix; $-0.0441$ to $-0.0187$ on post-cutoff text).}
  \label{tab:app_ladder}
  \vskip 0.08in
  \centering
  \resizebox{\textwidth}{!}{%
  \begin{tabular}{@{}lrrrrrrrrrrrr@{}}
    \toprule
    Scale & Act.\ Mat.$^{\dagger}$ & Stored Mat.$^{\dagger}$ & Steps & Tokens & Act.\ / Stored TPP$^{\dagger}$ & Base / LLAL PFD$^{\ddagger}$ & $L_b$ & $H$ & $d_{\text{model}}$ & $d_{\text{ff}}$ & Peak LR & Base / \textbf{LLAL} Loss ($\downarrow$) \\
    \midrule
    $\mathrm{ld1}$ & $131.1\text{M}$ & $5.51\text{B}$ & $41.7\text{k}$ & $65.6\text{B}$ & $\mathbf{500.3}$ / $11.9$ & $2.31$ / $2.35$ & $17$ & $8$ & $768$ & $192$ & $1.00 \times 10^{-3}$ & $2.185$ / $\mathbf{2.150}$ \\
    $\mathrm{ld2}$ & $280.4\text{M}$ & $13.43\text{B}$ & $66.9\text{k}$ & $140.3\text{B}$ & $\mathbf{500.3}$ / $10.4$ & $7.65$ / $7.73$ & $23$ & $8$ & $1024$ & $256$ & $8.20 \times 10^{-4}$ & $1.998$ / $\mathbf{1.958}$ \\
    $\mathrm{ld3}$ & $438.2\text{M}$ & $19.35\text{B}$ & $83.6\text{k}$ & $219.2\text{B}$ & $\mathbf{500.1}$ / $11.3$ & $17.41$ / $17.52$ & $26$ & $12$ & $1152$ & $288$ & $7.30 \times 10^{-4}$ & $1.882$ / $\mathbf{1.859}$ \\
    $\mathrm{ld4}$ & $577.6\text{M}$ & $26.73\text{B}$ & $91.9\text{k}$ & $289.1\text{B}$ & $\mathbf{500.5}$ / $10.8$ & $27.38$ / $27.52$ & $29$ & $12$ & $1280$ & $320$ & $7.00 \times 10^{-4}$ & $1.816$ / $\mathbf{1.789}$ \\
    $\mathrm{ld5}$ & $909.9\text{M}$ & $45.29\text{B}$ & $108.5\text{k}$ & $455.1\text{B}$ & $\mathbf{500.1}$ / $10.0$ & $58.17$ / $58.40$ & $34$ & $12$ & $1536$ & $384$ & $6.60 \times 10^{-4}$ & $1.711$ / $\mathbf{1.688}$ \\
    \bottomrule
  \end{tabular}%
  }
  \vspace{2pt}
  \begin{flushleft}
  \scriptsize
  $^{\dagger}$ Active and stored non-embedding matrix parameters; Act.\ / Stored TPP denotes training tokens divided by active and stored non-embedding matrix parameters (global batch sizes: $192, 256, 320, 384, 512$ packed $8{,}192$-token sequences). $^{\ddagger}$ Total pretraining compute in PFLOP/s-days ($8.64 \times 10^{19}$ FLOPs; LLAL column includes full auxiliary-head FLOPs). Seed~2026 replicates $\mathrm{ld1}$--$\mathrm{ld3}$ at $\mathrm{TPP} \approx 500$, achieving $2.185 \to \mathbf{2.153}$, $1.997 \to \mathbf{1.961}$, and $1.885 \to \mathbf{1.860}$ on Held-out Validation ($3$-scale fitted computation efficiency $1.213\times$ vs.\ $1.218\times$ on seed~1234).
  \end{flushleft}
\end{table}

\subsection{Early Pathway Persistence, Load-Balance Stabilization, and CKA / LogitLens Protocol}

\begin{figure}[!htbp]
  \centering
  \includegraphics[width=\textwidth]{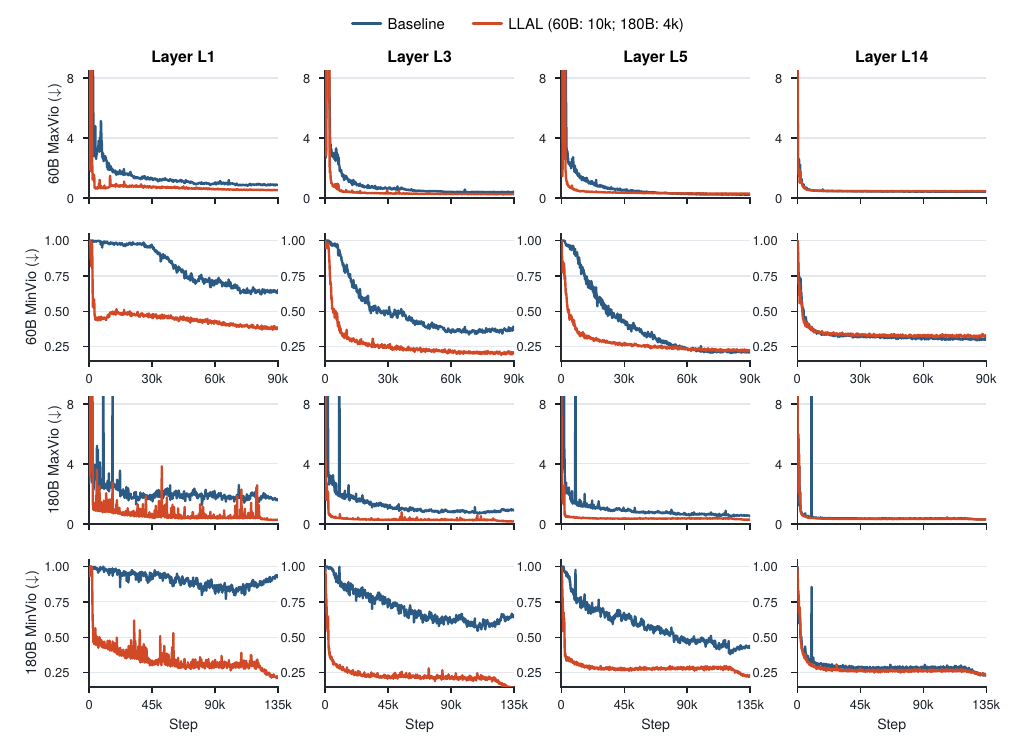}
  \caption{\textbf{LLAL significantly improves router load balance ($\operatorname{MaxVio}$ and $\operatorname{MinVio}$, $\downarrow$; $0$ = perfectly uniform dispatch) across 60B and 180B pretraining.} Smoothed trajectories across representative MoE layers ($\mathrm{L1}, \mathrm{L3}, \mathrm{L5}, \mathrm{L14}$) at 60B ($283\text{B}$ tokens, $90\text{k}$ steps, $T_{\text{aux}} = 10\text{k}$) and 180B ($849\text{B}$ tokens, $135\text{k}$ steps, $T_{\text{aux}} = 4\text{k}$). $\operatorname{MaxVio} = \max_i(L_i - \bar{L})/\bar{L}$ measures peak expert overload (y-axis zoomed to $[0, 8]$ to resolve steady-state trajectories); $\operatorname{MinVio} = (\bar{L} - \min_i L_i)/\bar{L}$ measures worst expert underload.}
  \label{fig:app_load_balance}
\end{figure}

Early-trajectory diagnostics on 60B explain how transient LLAL supervision becomes self-sustaining after $s = T_{\text{aux}}$. In \texttt{Baseline}, zeroing $\mathrm{L1}$'s routed output raises loss by $0.258$~nats at step $500$ but drops to $0.031$~nats by step $2{,}000$ as deeper blocks ($\mathrm{L15}$ direct decoding improving $5.88 \to 4.88$~nats) take over prediction, followed by shallow attention contextual share collapsing ($0.37 \to 0.03$) by step $5{,}000$. Under $10\text{k}$ LLAL, once the auxiliary head turns off at step $10{,}000$, part of the direct surface readout migrates upward (direct decoding cross-entropy at $\mathrm{L1}$ rebounds by $0.5$--$0.9$~nats), yet $\mathrm{L1}$'s true causal ablation penalty \emph{continues rising} ($0.33 \to 0.39$~nats) and contextual share remains stable ($0.457$) from step $10\text{k}$ through $80\text{k}$: because upper layers now consume $\mathrm{L1}$'s contextual features, disrupting $\mathrm{L1}$ immediately raises the primary loss, so ordinary gradient descent preserves the division of labor. Simultaneously, \cref{fig:app_load_balance} shows that brief early LLAL dramatically flattens early $\operatorname{MaxVio}$ overload, shortens shallow $\operatorname{MinVio} \approx 1$ underload, and eliminates sharp mid-training $\operatorname{MaxVio}$ spikes at 180B without any objective targeting routing balance.

For the whole-network representation analysis in \cref{sec:effective_depth} (\cref{fig:cka_depth}), layer-output residual states $\mathbf{h}^{(\ell)}$ are collected uniformly across 180B (MoE blocks $\mathrm{L1}$--$\mathrm{L39}$), 60B ($\mathrm{L0}$--$\mathrm{L31}$), and 60B-2T ($\mathrm{L0}$--$\mathrm{L31}$) on held-out validation shards after standard exclusion of delimiter and massive-activation outlier tokens ($n \approx 4{,}084$ tokens across held-out documents). Given cross-model unbiased Linear CKA similarities $S_{i,\ell} = \mathrm{CKA}(\mathbf{h}_{\text{Base}}^{(i)}, \mathbf{h}_{\text{LLAL}}^{(\ell)})$ \cite{kornblith2019cka}, each LLAL layer $\ell$ is mapped to its top-5 similarity-weighted \texttt{Baseline} centroid $a_\ell = \sum_{i \in \operatorname{Top5}(\ell)} S_{i,\ell} \, i / \sum_{i \in \operatorname{Top5}(\ell)} S_{i,\ell}$ and plotted as the effective-depth gain $a_\ell - \ell$ across all three scales (\cref{fig:cka_depth}b). For Procrustes Rotated LogitLens \cite{nostalgebraist2020logitlens,belrose2023tunedlens}, an orthogonal rotation $R_\ell = U_\ell V_\ell^\top$ ($U_\ell \Sigma_\ell V_\ell^\top = \tilde{\mathbf{H}}_{\text{tr}}^{(\ell)\top} \tilde{\mathbf{H}}_{\text{tr}}^{(D-1)}$ on RMS-normalized training-shard states) aligns layer $\ell$'s coordinate frame to the final layer without adding scale or affine capacity before evaluating held-out $\mathrm{KL}(p_{\text{final}} \,\Vert\, p_{\ell,\text{rot}})$ through the model's own $\mathrm{Norm}_{\text{final}}$ and $W_{\text{lm}}$.

\section{Complementary PopQA Single-Layer Routed-Expert Ablations}
\label{app:popqa}

\begin{figure}[!htbp]
  \centering
  \includegraphics[width=0.52\textwidth]{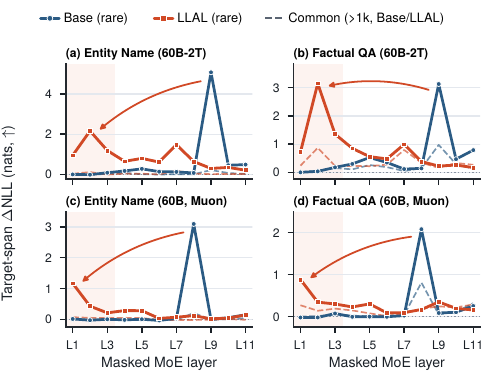}
  \caption{\textbf{Complementary 60B PopQA single-layer routed-expert ablations ($\Delta\text{NLL}$ in nats/span, $\uparrow$ = stronger reliance on masked layer, across $\mathrm{L1}$--$\mathrm{L11}$).} Stratified by FineWeb subject frequency into \emph{rare} ($\le 100$ occurrences, solid) and \emph{common} ($> 1{,}000$ occurrences, blue/red dashed) for Entity-Name Completion \textbf{(a, c)} and 10-relation Factual QA \textbf{(b, d)} on \texttt{60B-2T} ($1.88\text{T}$ tokens, $299\text{k}$ steps) and \texttt{60B Muon} ($283\text{B}$ tokens, $90\text{k}$ steps). Under LLAL, curved arrows and shaded $\mathrm{L1}$--$\mathrm{L3}$ highlight how rescued shallow experts absorb a substantial rare-entity lookup component previously deferred to $\mathrm{L8}$/$\mathrm{L9}$.}
  \label{fig:app_popqa}
\end{figure}

While \cref{sec:effective_depth} establishes that LLAL advances layer-wise representations across the entire network, single-layer routed-expert ablations on PopQA \cite{mallen2023popqa} provide a complementary probe of one concrete sub-function acquired by rescued shallow experts: local $n$-gram composition and rare-entity recall (\cref{fig:app_popqa}, \cref{tab:app_popqa_names,tab:app_popqa_qa}). Across four 60B models---\texttt{60B-2T} Baseline and LLAL ($1.88\text{T}$ tokens, $299\text{k}$ steps, $T_{\text{aux}} = 4\text{k}$) and \texttt{60B Muon} Baseline and LLAL ($283\text{B}$ tokens, $90\text{k}$ steps, Muon router, $T_{\text{aux}} = 10\text{k}$)---subjects from $6{,}417$ PopQA entity-name continuations and $11{,}822$ factual prompts are stratified by exact word-boundary occurrence counts in FineWeb \texttt{sample-10BT} ($14.87\text{M}$ documents; \citealp{penedo2024fineweb}) into \emph{rare} ($\le 100$ occurrences) and \emph{common} ($> 1{,}000$ occurrences). For each MoE layer $\mathrm{L1}$--$\mathrm{L11}$ individually, we zero-mask that single layer's routed experts and measure the resulting increase in teacher-forced canonical target-span negative log-likelihood ($\Delta\text{NLL}$, nats/span; higher $\Delta\text{NLL}$ indicates stronger predictive reliance on that layer) over each model's intact exact-match predictions (using a 3-shot QA preamble across $10$ factual relations: \texttt{director}, \texttt{screenwriter}, \texttt{author}, \texttt{composer}, \texttt{producer}, \texttt{father}, \texttt{mother}, \texttt{place of birth}, \texttt{capital}, \texttt{capital of}). Under both training regimes, \texttt{Baseline} exhibits near-zero sensitivity in $\mathrm{L1}$--$\mathrm{L2}$ and defers strong rare-entity sensitivity to $\mathrm{L8}$/$\mathrm{L9}$, whereas LLAL shifts substantial rare-entity lookup forward into $\mathrm{L1}$--$\mathrm{L3}$ while maintaining balanced utilization across deeper layers.

\begin{table}[!htbp]
  \caption{\textbf{PopQA entity-name completion single-layer routed-expert ablation on 60B models ($\Delta\text{NLL}$ in nats/span when zeroing layer $\mathrm{L}\ell$'s routed experts; formatted as \texttt{rare / common}).} Rare: $\le 100$ FineWeb \texttt{sample-10BT} occurrences; common: $> 1{,}000$ occurrences. Intact exact-match target counts ($n_{\text{rare}} / n_{\text{common}}$): \texttt{60B-2T} Base $279/204$, \texttt{LLAL-2T} $294/216$; \texttt{60B Muon} Base $263/204$, \texttt{Muon + LLAL} $272/205$.}
  \label{tab:app_popqa_names}
  \vskip 0.08in
  \centering
  \footnotesize
  \begin{tabular}{@{}lcccc@{}}
    \toprule
    Masked MoE Layer & \texttt{60B-2T} Baseline & \textbf{\texttt{60B-2T LLAL}} ($4\text{k}$) & \texttt{60B Muon} Baseline & \textbf{\texttt{60B Muon + LLAL}} ($10\text{k}$) \\
    \midrule
    $\mathrm{L1}$ & $-0.009 / -0.006$ & $\mathbf{0.944} / \phantom{-}0.025$ & $\phantom{-}0.012 / \phantom{-}0.000$ & $\mathbf{1.169} / \phantom{-}0.069$ \\
    $\mathrm{L2}$ & $-0.021 / -0.018$ & $\mathbf{2.158} / \phantom{-}0.108$ & $-0.029 / -0.009$ & $\mathbf{0.427} / \phantom{-}0.049$ \\
    $\mathrm{L3}$ & $\phantom{-}0.077 / \phantom{-}0.016$ & $\mathbf{1.184} / -0.015$ & $\phantom{-}0.001 / -0.007$ & $\phantom{-}0.210 / \phantom{-}0.038$ \\
    $\mathrm{L4}$ & $\phantom{-}0.165 / \phantom{-}0.068$ & $\phantom{-}0.644 / \phantom{-}0.030$ & $-0.018 / -0.020$ & $\phantom{-}0.284 / \phantom{-}0.049$ \\
    $\mathrm{L5}$ & $\phantom{-}0.270 / \phantom{-}0.003$ & $\phantom{-}0.790 / \phantom{-}0.027$ & $\phantom{-}0.001 / \phantom{-}0.014$ & $\phantom{-}0.280 / \phantom{-}0.043$ \\
    $\mathrm{L6}$ & $\phantom{-}0.129 / -0.013$ & $\phantom{-}0.607 / -0.003$ & $-0.037 / -0.016$ & $\phantom{-}0.030 / -0.021$ \\
    $\mathrm{L7}$ & $\phantom{-}0.117 / \phantom{-}0.002$ & $\phantom{-}1.476 / \phantom{-}0.167$ & $\phantom{-}0.028 / -0.011$ & $\phantom{-}0.068 / -0.019$ \\
    $\mathrm{L8}$ & $\phantom{-}0.065 / \phantom{-}0.002$ & $\phantom{-}0.633 / \phantom{-}0.038$ & $\mathbf{3.098} / \phantom{-}0.203$ & $\phantom{-}0.119 / -0.021$ \\
    $\mathrm{L9}$ & $\mathbf{5.077} / \phantom{-}0.208$ & $\phantom{-}0.289 / \phantom{-}0.005$ & $-0.007 / -0.008$ & $\phantom{-}0.016 / -0.010$ \\
    $\mathrm{L10}$ & $\phantom{-}0.449 / \phantom{-}0.062$ & $\phantom{-}0.341 / \phantom{-}0.017$ & $\phantom{-}0.054 / \phantom{-}0.002$ & $\phantom{-}0.041 / \phantom{-}0.005$ \\
    $\mathrm{L11}$ & $\phantom{-}0.481 / \phantom{-}0.013$ & $\phantom{-}0.201 / \phantom{-}0.009$ & $\phantom{-}0.146 / \phantom{-}0.040$ & $\phantom{-}0.141 / -0.015$ \\
    \bottomrule
  \end{tabular}
\end{table}

\clearpage
\begin{table}[!t]
  \caption{\textbf{PopQA 10-relation factual QA single-layer routed-expert ablation on 60B models ($\Delta\text{NLL}$ in nats/span when zeroing layer $\mathrm{L}\ell$'s routed experts; formatted as \texttt{rare / common}).} Intact exact-match target counts ($n_{\text{rare}} / n_{\text{common}}$): \texttt{60B-2T} Base $678/788$, \texttt{LLAL-2T} $721/814$; \texttt{60B Muon} Base $389/602$, \texttt{Muon + LLAL} $420/635$.}
  \label{tab:app_popqa_qa}
  \vskip 0.08in
  \centering
  \footnotesize
  \begin{tabular}{@{}lcccc@{}}
    \toprule
    Masked MoE Layer & \texttt{60B-2T} Baseline & \textbf{\texttt{60B-2T LLAL}} ($4\text{k}$) & \texttt{60B Muon} Baseline & \textbf{\texttt{60B Muon + LLAL}} ($10\text{k}$) \\
    \midrule
    $\mathrm{L1}$ & $-0.004 / \phantom{-}0.001$ & $\mathbf{0.713} / \phantom{-}0.233$ & $-0.023 / \phantom{-}0.000$ & $\mathbf{0.882} / \phantom{-}0.269$ \\
    $\mathrm{L2}$ & $\phantom{-}0.031 / \phantom{-}0.056$ & $\mathbf{3.154} / \phantom{-}0.865$ & $-0.023 / \phantom{-}0.009$ & $\mathbf{0.343} / \phantom{-}0.137$ \\
    $\mathrm{L3}$ & $\phantom{-}0.172 / \phantom{-}0.151$ & $\mathbf{1.355} / \phantom{-}0.228$ & $\phantom{-}0.072 / \phantom{-}0.051$ & $\phantom{-}0.298 / \phantom{-}0.188$ \\
    $\mathrm{L4}$ & $\phantom{-}0.295 / \phantom{-}0.102$ & $\phantom{-}0.849 / \phantom{-}0.222$ & $-0.006 / \phantom{-}0.021$ & $\phantom{-}0.228 / \phantom{-}0.145$ \\
    $\mathrm{L5}$ & $\phantom{-}0.522 / \phantom{-}0.256$ & $\phantom{-}0.554 / \phantom{-}0.215$ & $-0.003 / \phantom{-}0.004$ & $\phantom{-}0.300 / \phantom{-}0.075$ \\
    $\mathrm{L6}$ & $\phantom{-}0.345 / \phantom{-}0.180$ & $\phantom{-}0.474 / \phantom{-}0.270$ & $-0.006 / \phantom{-}0.022$ & $\phantom{-}0.087 / \phantom{-}0.012$ \\
    $\mathrm{L7}$ & $\phantom{-}0.113 / \phantom{-}0.043$ & $\phantom{-}0.991 / \phantom{-}0.791$ & $\phantom{-}0.022 / \phantom{-}0.039$ & $\phantom{-}0.093 / \phantom{-}0.076$ \\
    $\mathrm{L8}$ & $\phantom{-}0.138 / \phantom{-}0.142$ & $\phantom{-}0.379 / \phantom{-}0.339$ & $\mathbf{2.080} / \phantom{-}0.808$ & $\phantom{-}0.167 / \phantom{-}0.184$ \\
    $\mathrm{L9}$ & $\mathbf{3.133} / \phantom{-}0.971$ & $\phantom{-}0.219 / \phantom{-}0.154$ & $\phantom{-}0.084 / \phantom{-}0.050$ & $\phantom{-}0.347 / \phantom{-}0.242$ \\
    $\mathrm{L10}$ & $\phantom{-}0.464 / \phantom{-}0.292$ & $\phantom{-}0.255 / \phantom{-}0.328$ & $\phantom{-}0.102 / \phantom{-}0.110$ & $\phantom{-}0.194 / \phantom{-}0.217$ \\
    $\mathrm{L11}$ & $\phantom{-}0.785 / \phantom{-}0.120$ & $\phantom{-}0.165 / \phantom{-}0.264$ & $\phantom{-}0.250 / \phantom{-}0.318$ & $\phantom{-}0.156 / \phantom{-}0.288$ \\
    \bottomrule
  \end{tabular}
\end{table}

\section{Audits of Publicly Released Open-Source MoE Checkpoints and External Pretraining Reports}
\label{app:opensource}

To verify whether early-layer routed-expert pathologies arise across external training stacks and moderate sparsity levels ($E \in [256, 512]$), we audited weight norms and shallow branch sensitivity on publicly released MoE checkpoints and cross-referenced concurrent large-scale pretraining reports (\cref{tab:app_opensource}):
\begin{itemize}
  \item \textbf{Dense prefixes of $3$--$4$ layers (\texttt{DeepSeek-V3} \cite{deepseekai2024v3}; \texttt{Ling-1T}):} Using $3$ or $4$ initial dense blocks with top-$8/256$ routing avoids collapse in $\mathrm{L0}$--$\mathrm{L2}$/$\mathrm{L3}$, while mild expert-norm depressions appear in the first subsequent MoE blocks.
  \item \textbf{All-MoE softmax-routed models (\texttt{Qwen3.5-397B-A17B} \cite{qwen35card2026}):} With $0$ dense layers and top-$10/512$ softmax routing plus load-balancing auxiliary loss, several earliest MoE layers exhibit depressed expert norms and minor sensitivity under branch masking.
  \item \textbf{Muon-trained models (\texttt{Step-3.5-Flash} \cite{step35flash2026}; \texttt{GLM-5}):} Combining Muon with $2$--$3$ initial dense blocks and $E \in \{256, 288\}$ yields uniform released expert norms across depth (StepFun's technical report independently notes layer-wise norm collapse risks during training \cite{step35flash2026}).
  \item \textbf{Concurrent external pretraining reports (\texttt{Bienenelfe / Kolibri} \cite{alephalpha2026bienenelfe}; \texttt{Marin 535B-A23B} \cite{dial2026marin}):} Concurrent technical reports independently document the same early-layer pathology from internal pretraining diagnostics. In \texttt{Bienenelfe} ($78.1\text{B}$ total / $3.46\text{B}$ active parameters across $50$ all-MoE layers with exact quantile balancing), \citet{alephalpha2026bienenelfe} observe that even though expert loads are balanced, the first two MoE layers make almost no functional use of their routed experts. Likewise, in \texttt{Marin 535B-A23B} ($48$ all-MoE layers, top-$8/384$ latent MoE with $2$ shared experts, sigmoid quantile balancing, and Muon-based training), \citet{dial2026marin} reports dead neurons concentrated in early-layer routed experts whose pruning is nearly loss-neutral.
\end{itemize}

\begin{table}[!htbp]
  \caption{\textbf{Audit of publicly released open-source sparse MoE checkpoints and concurrent pretraining reports for early-layer routed-expert structure.} Summarizes reported optimizer, top-$K/E$ routing and shared-expert count, number of leading dense layers before the first MoE block, and observed shallow routed-expert diagnostics.}
  \label{tab:app_opensource}
  \vskip 0.08in
  \centering
  \resizebox{\textwidth}{!}{%
  \begin{tabular}{@{}>{\raggedright\arraybackslash}p{3.9cm}lll>{\raggedright\arraybackslash}p{6.0cm}@{}}
    \toprule
    Public Model / Report & Optimizer & Routing ($K/E$, Shared) & Dense Prefix & Observed Early-Layer Structure \\
    \midrule
    \texttt{DeepSeek-V3} \cite{deepseekai2024v3} & AdamW (report) & Sigmoid, $8/256$, $1$ shared & $3$ layers & Mild norm dip in earliest MoE blocks after $\mathrm{L2}$. \\
    \texttt{Ling-1T} & AdamW (release) & Sigmoid, $8/256$, $1$ shared & $4$ layers & Similar mild early-MoE norm dip after dense prefix. \\
    \texttt{Qwen3.5-397B-A17B} \cite{qwen35card2026} & AdamW (card) & Softmax, $10/512$, $1$ shared & $0$ layers & Depressed weight norms and low masking impact in earliest MoE layers. \\
    \texttt{Step-3.5-Flash} \cite{step35flash2026} & Muon (report) & Sigmoid, $8/288$, $1$ shared & $2$--$3$ layers & Uniform released norms (collapse risk noted in report). \\
    \texttt{GLM-5} & Muon (release) & Sigmoid, $8/256$, $1$ shared & $3$ layers & Uniform expert norms across MoE layers. \\
    \texttt{Bienenelfe} \cite{alephalpha2026bienenelfe} & Report (EQB) & EQB, $50$-layer all-MoE & $0$ layers & Balanced loads, yet first $2$ MoE layers make almost no use of routed experts (report). \\
    \texttt{Marin 535B-A23B} \cite{dial2026marin} & Muon (report) & Sigmoid QB, $8/384$, $2$ shared & $0$ layers & Dead neurons concentrated in earliest routed experts; pruning nearly loss-neutral (report). \\
    \bottomrule
  \end{tabular}%
  }
\end{table}

\end{document}